\documentclass{cpbtex}
\usepackage{amsmath}
\usepackage{amssymb}
\usepackage{algorithm}
\usepackage{algorithmic}
\usepackage{subfigure}
\usepackage{subcaption}
\usepackage{cleveref}
\usepackage{booktabs}
\usepackage{graphicx}
\usepackage[dvipsnames]{xcolor}

\crefname{figure}{Fig.}{Figs.}
\Crefname{figure}{Figure}{Figures}
\crefname{section}{Sec.}{Secs.}
\Crefname{section}{Section}{Sections}

\usepackage{amsthm}
\usepackage{bm}

\renewcommand{\today}{\ifcase\month\or
	January\or February\or March\or April\or May\or June\or
	July\or August\or September\or October\or November\or December\fi
	~\number\day, \number\year}
\newtheorem{remark}{Remark}

\begin{document}

	\title{Flow matching-based segmentation of non-Gaussian time series}
	
	\author{Yuting Liang(梁钰婷)$^{1}$, \ Xintong Wang(王欣童)$^{2}$, \ Ling Guo(郭玲)$^{2}$, \ Hao Wu(吴昊)$^{3}$\thanks{Corresponding author. E-mail:~hwu81@sjtu.edu.cn}\\
		$^{1}${School of Mathematical Sciences, Tongji University, Shanghai 200092, China}\\  
		$^{2}${Department of Mathematics, Shanghai Normal University, Shanghai 200234, China}\\ 
		$^{3}${School of Mathematical Sciences, Institute of Natural Sciences,}\\ {and MOE-LSC, Shanghai Jiao Tong University, Shanghai 200240, China}}   
	
	\date{\today}
	\maketitle
	
	\begin{abstract}
		Time series segmentation for identifying persistent dynamical regimes is a fundamental problem in complex dynamical systems and nonequilibrium statistical physics. However, existing approaches typically rely on strong structural or distributional assumptions, including prescribed dynamical models, parametric forms of state distributions, and manually prescribed low-dimensional summary statistics for segment separation. These requirements limit their applicability in real-world scenarios involving high-dimensional and non-Gaussian data. To address these challenges, we develop a flow matching-based framework for modeling and segmenting non-stationary and non-Gaussian time series. The proposed model consists of two components. The first is a collection of regime-specific continuous flow models, which provide accurate and scalable representations of state distributions across different regimes without requiring predefined distribution families or manually prescribed statistical summaries. The second is a neural network-based soft assignment function, which, together with the proposed temporal smoothing and balance regularization terms, enables reliable segmentation for time series with persistent structures. The effectiveness and robustness of the proposed method are demonstrated on three benchmarks, including two synthetic non-stationary datasets and a molecular system.
	\end{abstract}  

    
    
	\section{Introduction}
	
	Time series observed in complex dynamical systems often reflect transitions among hidden dynamical regimes, with important examples arising in molecular dynamics simulations \cite{crippa2023detecting}, materials modeling \cite{liang2022learning}, climate systems \cite{pepin2022climate, vautard2023heat}, and nonequilibrium experiments \cite{li2022investigations}. A central task in analyzing such data is to characterize complex temporal structures and identify persistent dynamical regimes, metastable basins, or phase-transition states from noisy observations \cite{ni2025baseline,tang2025interval,becchi2024layer,liang2022learning,zhang2023mutation}. For example, molecular systems may switch among metastable conformational states on a free-energy landscape, while atomic trajectories in materials systems may encode distinct physical states during phase transitions. In this context, time series segmentation provides an essential tool for extracting physically interpretable state information from complex dynamical data. However, time series arising from complex dynamical systems are typically high-dimensional and non-Gaussian, and are often affected by thermal fluctuations or observational noise, making accurate and stable segmentation challenging. These challenges motivate the development of more general and efficient computational methods.

		From a modeling perspective, existing time series segmentation methods can be broadly categorized into discriminative and generative approaches. Discriminative methods focus on directly identifying boundaries between segments. Classical geometric clustering approaches, including K-means \cite{huang2016time, paparrizos2017fast}, fuzzy C-means \cite{hoppner1999fuzzy, song2019new}, and fuzzy regression clustering \cite{hathaway1993switching}, have been widely applied to time series segmentation by partitioning observations into distinct groups through the minimization of distance-based criteria in the observation space. However, these methods typically treat observations as an unordered collection and neglect temporal dependencies, thereby failing to capture the persistence of underlying dynamical regimes. To address this limitation, Horenko et al. proposed a more flexible framework based on the finite element method (FEM) \cite{horenko2010finite, horenko2010clustering}, where the indicator function of segment membership is relaxed to a continuous assignment function from time to the probability simplex, and temporal persistence is enforced through regularization of its temporal variation. In addition, nonparametric change-point detection methods, such as kernel-based approaches \cite{harchaoui2007retrospective, harchaoui2008kernel} and rank-based methods \cite{wang2020rank}, identify segment boundaries by optimizing cost functions that measure statistical homogeneity within segments while penalizing model complexity \cite{truong2020selective}. Despite their effectiveness, discriminative approaches generally rely on the availability of informative low-dimensional summary statistics for regime discrimination. This limitation makes them less effective for high-dimensional data. 
	
	Generative approaches, in contrast, aim to provide an explicit probabilistic characterization of observations within each regime. Representative parametric models, including hidden Markov models (HMMs) \cite{kehagias2006time, islam2026hidden}, Gaussian models \cite{becchi2024layer}, Gaussian mixture models \cite{povinelli2004time, same2011model, same2012online, hallac2019greedy}, and GARCH models \cite{mikosch2004changes, zhu2026panel}, assume that the data are generated from a finite collection of parametric distributions. While these methods are theoretically well-founded and allow for tractable inference, they rely on restrictive assumptions on the underlying probabilistic structure of the hidden and observed processes (e.g., Markovianity or Gaussianity), which are often violated in real-world time series with complex, non-Gaussian characteristics. To relax the reliance on simple parametric distributions, Horenko et al.~extended their FEM framework by modeling the distribution within each segment using an exponential family representation derived from the maximum entropy principle \cite{jaynes1957information}. This approach was first developed for one-dimensional time series \cite{marchenko2018towards} and later extended to multidimensional settings \cite{horenko2020computationally}. Despite these advances, existing generative methods remain constrained by model specification and computational complexity, which limits their scalability and flexibility in high-dimensional and strongly non-Gaussian settings.
	
	In recent years, deep generative models have become a powerful paradigm for time series modeling due to their ability to capture high-dimensional and non-Gaussian distributions \cite{lin2024diffusion, wang2025energy, wang2025flow, ruhling2023dyffusion, naiman2024utilizing}. They have also been used in complex physical systems to learn metastable representations, generate molecular conformations, and emulate dynamical trajectories \cite{wang2025energy,zhang2024flow,baldan2026physics}. Notably, flow matching \cite{lipman2023flow, klein2023equivariant, liu2024instaflow} has attracted increasing attention as an efficient framework for learning and sampling complex distributions, with applications in image generation \cite{dao2023flowmatching}, molecular dynamics \cite{zhang2024flow}, and scientific computing \cite{baldan2026physics}. It generates samples from a target distribution by transporting samples from a simple distribution through a continuous flow governed by a velocity field, which is usually parameterized by a neural network. In particular, one can design structured velocity fields conditioned on specific context variables and utilize the learned flow to approximate the corresponding conditional distributions \cite{zheng2023guided, liu2024instaflow, feng2025on}. Although some flow matching-based time series modeling and forecasting approaches have been developed \cite{tamir2024conditional, zhang2024trajectory, he2025timeflow}, its potential for segmentation and regime identification remains unexplored.
	
    In this paper, we propose a novel flow matching-based framework for modeling and segmenting multivariate non-Gaussian time series. The core idea is to learn a mixture form of time-dependent velocity fields that characterize the conditional distribution of observations at arbitrary time points. Specifically, the target velocity field model consists of two key components: regime-specific velocity fields, and a time-dependent soft assignment function that determines the contribution of each velocity field over time. This formulation enables flexible modeling of complex high-dimensional distributions without relying on manually prescribed low-dimensional summary statistics, while also providing interpretable temporal segmentation through the learned assignment function. To ensure the stability and well-posedness of time series modeling, we further introduce a temporal smoothing regularization that encourages persistence of regime assignments, and a balance regularization that prevents degenerate solutions. After training, the evolving distribution of the time series can be effectively captured through continuous flows, and the segmentation can be naturally inferred from the assignment functions. Numerical results on synthetic and real-world datasets demonstrate the effectiveness of the proposed framework in identifying distributional shifts, temporally persistent regimes, and transitions between them. When applied to the analysis of complex physical systems, this formulation offers the advantage of separating two tasks that are often entangled in existing methods: the flexible representation of regime-dependent non-Gaussian distributions and the identification of temporally persistent state assignments. This makes the method useful for extracting physically meaningful regimes from high-dimensional observations without prescribing manually selected reaction coordinates for segmentation, parametric emission models, or a specific transition matrix.
	
	The remainder of this paper is organized as follows. \Cref{sec:Preliminary}~.~  outlines the problem formulation of non‑stationary time series segmentation, and reviews the flow matching framework. The proposed flow matching‑based segmentation method is detailed in \Cref{sec:Modeling}~.~ \Cref{sec:Training}~~  introduces the loss function, regularization terms, training algorithm, and comparison with related works. \Cref{sec:metastable}~~ discusses the connection between the proposed segmentation framework and metastability in Markov processes. \Cref{sec:Results}~~ demonstrates the performance of the proposed method through several synthetic and real‑world benchmark datasets. Finally, concluding remarks and future research directions are discussed in \Cref{sec:Conclusion}
	
	\section{Preliminary}
	\label{sec:Preliminary}
	
	\subsection{~Problem settings}
	\label{sec:Problem}
	
	We consider a non-stationary multivariate time series \(\{\bm x_t\}_{t\in[0,T]}\) in \(\mathbb R^d\), where \(\bm x_t\) denotes the observed state of a complex dynamical system at time \(t\). We assume that the time interval \([0,T]\) can be partitioned into \(K\) segments
	\[
	[0,T]=\bigcup_{k=1}^K \mathcal T_k,
	\]
	where each \(\mathcal T_k\) corresponds to a persistent physical regime or metastable dynamical environment. For $t\in\mathcal T_k$, the observations $\bm x_t$ are assumed to be generated from an underlying distribution $p_k$ associated with the corresponding regime.
	
	In this work, both the segmentation \(\{\mathcal T_k\}_{k=1}^K\) and the corresponding distributions \(\{p_k\}_{k=1}^K\) are assumed to be unknown. Instead, only a dataset
	\[
	\mathcal D=\{(\bm x_t,t)\mid t=t_1,\ldots,t_N\}\subset \mathbb{R}^d\times[0,T]
	\]
	is available, where the time indices are arranged in ascending order, but are not necessarily evenly spaced. Our goal is to recover the underlying segmentation solely from the dataset \(\mathcal D\).

	    It is worth emphasizing that our objective is to \emph{achieve accurate segmentation directly in the high-dimensional observation space, without using manually prescribed low-dimensional summary statistics}, e.g., selected moments of the data distribution or low-dimensional subspaces containing the observations. This gives rise to a challenging task of detecting changes in complex, high-dimensional data. To address this challenge, we develop in this paper a method based on flow matching, which offers a flexible framework for representing complex distributions and tracking their temporal evolution, thereby enabling effective identification of change points in time series data.

	\begin{remark}
		The above objective does not preclude the use of data preprocessing or feature extraction. As in generative modeling more broadly, an appropriate representation of high-dimensional data can facilitate effective modeling \cite{kohler2020equivariant,kohler2021smooth}. Our focus here is specifically on avoiding the reliance on manually prescribed low-dimensional summary statistics for segmentation. Appropriate feature extraction may still improve the representation of complex observations, but a systematic investigation of such techniques is beyond the scope of this work.
	\end{remark}
	
	\subsection{~Flow matching}\label{sec:fm}
	Flow matching (FM) is a powerful framework for solving generative modeling problems. To make this paper self-contained, 
	we briefly introduce FM using the framework proposed by 
	\cite{liu2023rectifiedflow}.
	
	Given a complex target distribution $p_{\mathrm{target}}$, one can construct a path 
	$\{\bm x^{s}\}_{s \in [0,1]}$ connecting samples from a simple initial distribution 
	$p_{\mathrm{init}}$ (e.g., a standard Gaussian) to samples from 
	$p_{\mathrm{target}}$, defined as
	\begin{equation*}
		\bm x^{s} = H(\bm x^{0}, \bm x^{1}, s)
		\;\triangleq\; s \bm x^{1} + (1-s) \bm x^{0}, \quad \text{for } \bm x^0 \sim p_{\mathrm{init}},\; \bm x^1 \sim p_{\mathrm{target}}.
	\end{equation*}
	Here, we use the superscript $s$ to denote the virtual time in FM, 
	to distinguish it from the physical time $t$. It can be shown that, for any 
	$s \in [0,1]$, the marginal distribution of $\bm x^{s}$ coincides with that induced 
	by the following ODE (see Theorem 3.3 in \cite{liu2023rectifiedflow}):
	\[
	\frac{\mathrm{d}\bm x^{s}}{\mathrm{d}s} = u(\bm x^{s},s), \quad \text{with } \bm x^{0} \sim p_{\mathrm{init}},
	\]
	where
	\begin{eqnarray*}
		u(\bm x,s) & = & \mathbb{E}
		\left[\partial_{s}H(\bm x^{0},\bm x^{1},s) \,\middle|\, H(\bm x^{0},\bm x^{1},s) = \bm x\right] \\
		& = & \mathbb{E}
		\left[\bm x^{1} - \bm x^{0} \,\middle|\, H(\bm x^{0},\bm x^{1},s) = \bm x\right],
	\end{eqnarray*}
	which represents the average velocity of all random paths passing through $\bm x$ at time $s$.
	
	From the above analysis, two conclusions can be drawn: First, the averaged 
	velocity field $u$ associated with stochastic paths connecting the initial and 
	target distributions provides a complete characterization of the target distribution 
	$p_{\mathrm{target}}$. Second, if the velocity field is approximated by a parametric 
	model $u_\theta$, its parameters $\theta$ can be obtained by minimizing the loss function $\mathbb{E}\left[\left\Vert u_\theta\left(\bm x^s,s\right)-(\bm x^{1}-\bm x^{0})\right\Vert ^{2}\right]$
	with $\bm x^s=H(\bm x^0,\bm x^1,s)$ and $s\sim\mathcal U(0,1)$.
	
	Notice that FM can also be used for conditional distribution modeling. For a target conditional distribution $p_{\mathrm{target}}(\bm x^{1}\mid c)$, we can construct an ODE $\mathrm{d}\bm x^{s}/\mathrm{d}s = u(\bm x^{s}, s; c)$ that transports samples from $\bm x^0\sim p_{\mathrm{init}}$ to $\bm x^1\sim p_{\mathrm{target}}(\bm x^{1}\mid c)$, where $u(\bm x,s;c) = \mathbb{E}[\bm x^{1} - \bm x^{0} \mid H(\bm x^0,\bm x^1,s) = \bm x, c]$ denotes the conditional average velocity field.
	In addition, the parametric model 
	of $u(\bm x,s;c)$ can be learned by solving the following regression problem:
	\[\min_\theta\mathbb{E}\!\left[
	\left\Vert 
	u_{\theta}(\bm x^{s}, s; c) - (\bm x^{1} - \bm x^{0})
	\right\Vert^{2}
	\right].\]
    
    In this work, the conditioning variable $c$ represents
    the observation time, and $\bm x^1$ denotes the
    corresponding observation (see the next section).
    Since only one observation is available at each time
    point in our dataset, it is difficult to construct
    an optimal transport coupling between $\bm x^0$
    and $\bm x^1$ conditioned on $c$, as in
    OT-based FM \cite{tong2024improving}.
    Instead, we adopt independent coupling:
    $(\bm x^1,c)$ is sampled jointly from the dataset,
    while $\bm x^0$ is sampled independently from
    $p_{\mathrm{init}}$.
    Furthermore, $s\sim\mathcal{U}(0,1)$ is sampled
    independently of $\bm x^0$, $\bm x^1$, and $c$.

	\section{Modeling}
	\label{sec:Modeling}
	Based on the assumptions in \Cref{sec:Problem}~~, we model the conditional distribution of the observation $\bm x_t$ at time $t$ using a time-dependent velocity field. Specifically, we consider a mixture representation
	\begin{eqnarray*}
		u_{\theta}(\bm x,s;t) & = & \sum_{k=1}^{K}\gamma_{\theta}^{k}(t)\,u_{\theta}^{k}(\bm x,s)\\
		& = & {\bm \Gamma}_{\theta}(t)^{\top}\bm U_{\theta}(\bm x,s).
	\end{eqnarray*}
	Here $\bm \Gamma_{\theta}(t) = (\gamma_{\theta}^{1}(t), \ldots, \gamma_{\theta}^{K}(t))^\top$ 
	is a one-hot vector for each time $t$, and $\gamma_{\theta}^{k}(t) = 1$ 
	indicates that the observation $\bm x_t$ is assigned to the $k$-th 
	underlying distribution $p_k$. $\bm U_\theta(\bm x,s)=\left(u_{\theta}^{1}(\bm x,s),\ldots,u_{\theta}^{K}(\bm x,s)\right)^\top$ approximates the averaged velocity fields 
	associated with $p_1, \ldots, p_K$.
	In this representation, the regime-specific fields $u_\theta^k(\bm x,s)$ are learned component functions, and their coefficients $\gamma_\theta^k(t)$ depend on the observation time $t$. Each $u_\theta^k$ is parameterized by a separate multilayer perceptron (MLP), and all component networks are optimized jointly with the assignment network.
	
	\begin{remark}
		In this formulation, the variable \(t\) indexes the observed non-stationary time series and determines the regime affiliation \(\bm \Gamma_\theta(t)\), whereas \(s\in[0,1]\) is a virtual time used only to define the probability transport from \(p_{\mathrm{init}}\) to a target observation distribution. Therefore, the velocity field \(u_{\theta}(\bm x,s;t)\) is a transport velocity in probability space conditioned on the observation time \(t\), and should not be interpreted as the physical velocity of the underlying dynamical system.
	\end{remark}

	According to the analysis in \Cref{sec:fm}~~, if the segmentation induced by 
	$\bm \Gamma_{\theta}(t)$ matches the true segmentation, and $\bm U_\theta(\bm x,s)$ satisfies
	\begin{equation*}
		u_\theta^{k}(\bm x,s) = \mathbb{E}_{\bm x^{0} \sim p_{\mathrm{init}},\, \bm x^{1} \sim p_{k}}
		\left[
		\bm x^{1} - \bm x^{0} \,\middle|\, H(\bm x^{0}, \bm x^{1}, s) = \bm x
		\right],
	\end{equation*}
	for all $k$,
	then the distribution of $\bm x_t$ can be recovered by solving:
	\begin{equation*}
		\frac{\mathrm{d}\bm x_t^{s}}{\mathrm{d}s} = u_{\theta}(\bm x_t^{s}, s; t), 
		\quad \text{with } \bm x_t^{0} \sim p_{\mathrm{init}},
	\end{equation*}
	where the resulting $\bm x_t^{1}$ follows the underlying distribution at time $t$.
	
	It is worth noting that enforcing $\bm \Gamma_{\theta}(t)$ to take values in the 
	set of one-hot vectors results in a computationally challenging combinatorial optimization problem. To address this issue, we adopt a strategy similar to \cite{horenko2010finite}, and relax the 
	range of $\bm \Gamma_{\theta}(t)$ to the probability simplex defined by
	\begin{equation}\label{eq:constraint}
		\sum_{k} \gamma_{\theta}^{k}(t) = 1, 
		\quad \gamma_{\theta}^{k}(t) \ge 0, \quad \forall k,\, t.
	\end{equation}
	Under this relaxation, $\gamma_{\theta}^{k}(t)$ can be interpreted as the probability that $\bm x_t$ is generated from $p_k$.
	
\begin{figure}[t]
		\centering
		\refstepcounter{figure}
		\includegraphics[width=\textwidth]{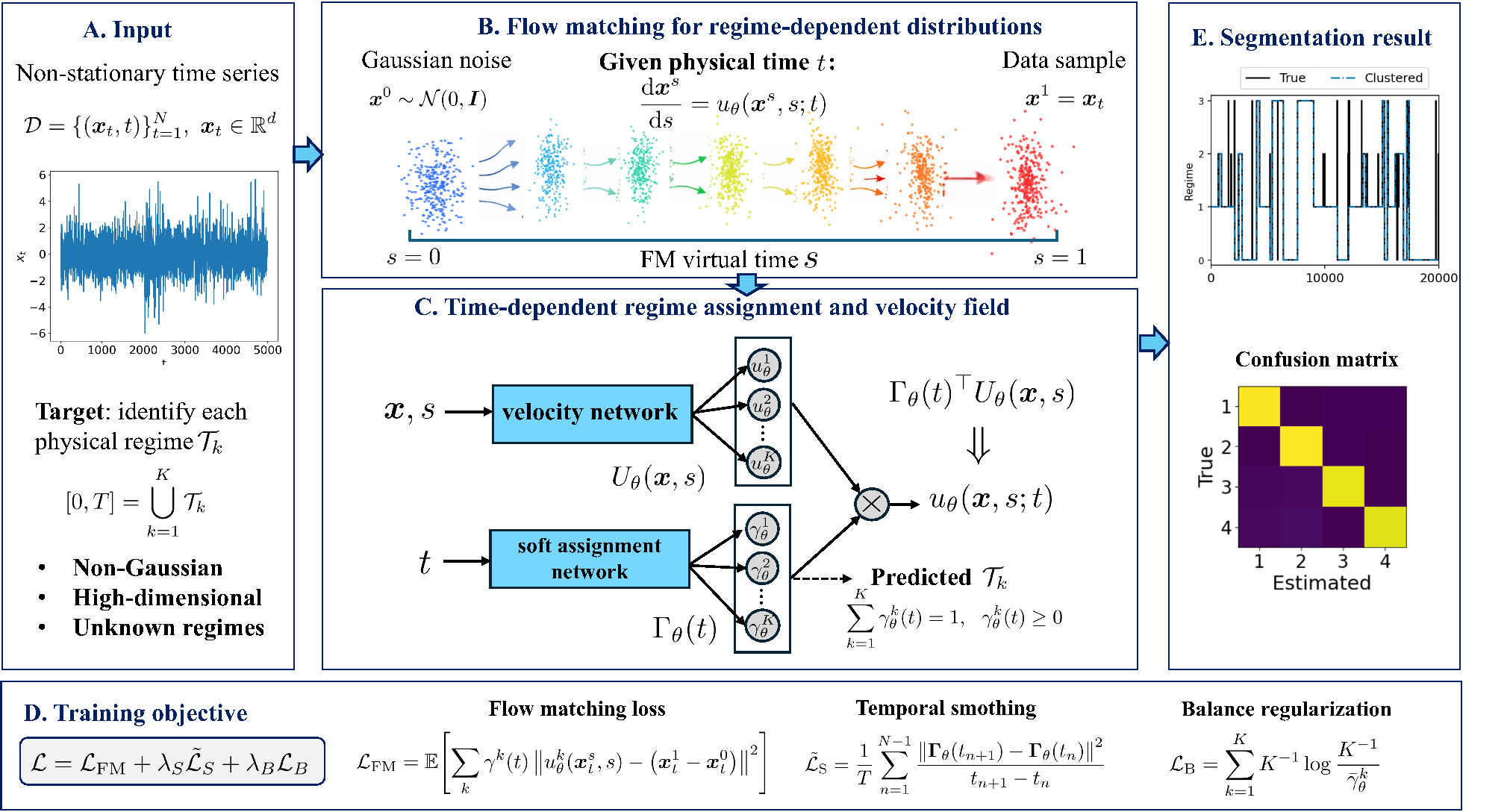}\\[8pt]
		\parbox[c]{15.0cm}
        {\vspace{6pt}
        \footnotesize{\bf Fig.~1.} Schematic of the flow matching-based segmentation method. The high-dimensional time series is partitioned into temporally persistent regimes through a learned assignment function, while flow matching is used to characterize the potentially non-Gaussian distribution associated with each regime. The assignment and flow models are jointly optimized to achieve distribution-aware temporal segmentation.}
		\label{fig:FMC}
	\end{figure}

	In this work, both $\bm \Gamma_{\theta}(t)$ and $\bm U_{\theta}(x,s)$ are modeled using 
	MLPs, with a $\mathrm{Softmax}$ output for $\bm \Gamma_{\theta}(t)$ 
	to enforce the simplex constraint~\eqref{eq:constraint}, and we
	incorporate Fourier 
	feature embeddings \cite{tancik2020fourier} into the model for $\bm \Gamma_{\theta}(t)$ to enhance its ability 
	to accurately capture distributional change points. Moreover, we fix the initial distribution as $p_{\mathrm{init}} = \mathcal{N}(0, \bm I)$ for FM. (See Appendix~\ref{app:model-details} 
	for further modeling details.) A systematic overview of the proposed method is illustrated in \cref{fig:FMC}. In the next section, we discuss how to train the neural network models for $\bm \Gamma_{\theta}$ and $\bm U_{\theta}$.
	
	\section{Training objective and optimization}
	\label{sec:Training}
	\subsection{~Flow matching loss}
	Based on the above analysis and discussion, we adopt the following loss function 
	to train the parameters of $\bm \Gamma_{\theta}$ and $u_{\theta}$ in this work:
	\begin{equation*}
		\mathcal{L}_{\mathrm{FM}} 
		= \mathbb{E}\!\left[
		\sum_{k} \gamma^{k}(t)
		\left\Vert 
		u_{\theta}^{k}\!\left(\bm x_{t}^{s}, s\right) - \left(\bm x_{t}^{1} - \bm x_{t}^{0}\right)
		\right\Vert^{2}
		\right],
	\end{equation*}
	where $(\bm x_{t}^{1}, t) = (\bm x_t, t)$ is drawn from the dataset $\mathcal{D}$, $\bm x_{t}^{0} \sim \mathcal{N}(0,\bm I)$, 
	$s \sim \mathcal{U}(0,1)$, and $\bm x_{t}^{s} = H(\bm x_{t}^{0}, \bm x_{t}^{1}, s)$. By Jensen's inequality and the simplex constraint~\eqref{eq:constraint}, we have
	\begin{eqnarray}
		\mathcal{L}_{\mathrm{FM}} & \ge & \mathbb{E}\left[\left\Vert \sum_{k}\gamma_\theta^{k}(t)\left(u_{\theta}^{k}\left(\bm x_{t}^{s},s\right)-\left(\bm x_{t}^{1}-\bm x_{t}^{0}\right)\right)\right\Vert ^{2}\right]\nonumber\\
		& = & \mathbb{E}\left[\left\Vert u_{\theta}(\bm x_{t}^{s},s;t)-\left(\bm x_{t}^{1}-\bm x_{t}^{0}\right)\right\Vert ^{2}\right].\label{eq:lower-bound}
	\end{eqnarray}
	It can be seen that $\mathcal{L}_{\mathrm{FM}}$ provides an upper bound on the MSE 
	of the conditional velocity field $u_{\theta}(\bm x,s;t)$.
	
	We use $\mathcal{L}_{\mathrm{FM}}$ as the training objective rather than the 
	velocity field error for two reasons: First, the inequality in \eqref{eq:lower-bound} becomes an equality 
	when $\bm \Gamma_{\theta}(t)$ is one-hot for all $t$. Hence, the ideal velocity field 
	$u(\bm x,s;t)$ also minimizes $\mathcal{L}_{\mathrm{FM}}$ in the infinite-data limit. 
	Second, in the case of a finite dataset, optimizing $\mathcal{L}_{\mathrm{FM}}$ tends 
	to promote nearly one-hot solutions for $\bm \Gamma_{\theta}(t)$ in our numerical 
	experiments. In fact, without additional constraints on the function class of 
	$\bm \Gamma_{\theta}$, it can be shown that there exists an optimal assignment that
is one-hot at every observed time point \(t_n\)
(see Appendix~\ref{app:FM-loss}).
	
	\subsection{~Regularization}
	To better capture the persistence of distributional regimes over time and to 
	avoid spurious rapid switching, we introduce a temporal smoothing regularization on 
	$\bm \Gamma_{\theta}(t)$:
	\begin{equation*}
		\mathcal{L}_{\mathrm{S}} 
		= \frac{1}{T}\int_{0}^{T} \left\Vert \frac{\partial \bm \Gamma_{\theta}(t)}{\partial t} \right\Vert^{2} \, \mathrm{d}t.
	\end{equation*}
	This term penalizes rapid temporal variations of $\bm \Gamma_{\theta}(t)$ and thus encourages more persistent regime assignments.
	
	Since the FM loss $\mathcal L_\mathrm{FM}$ depends only on the observed time points in a finite dataset, for any given $\Gamma_\theta$ we can construct a refined function $\tilde{\Gamma}_{\theta}$ as
	\begin{equation}\label{eq:refined-gamma}
		\tilde{\bm \Gamma}_{\theta}(t)=\left\{ \begin{array}{ll}
			\frac{t_{n+1}-t}{t_{n+1}-t_{n}}\,\bm \Gamma_{\theta}(t_{n})+\frac{t-t_{n}}{t_{n+1}-t_{n}}\,\bm \Gamma_{\theta}(t_{n+1}), & t_{n}\le t<t_{n+1} \text{ and } 1\le n<N,\\
			\bm \Gamma_{\theta}(t_{0}), & 0\le t<t_{0},\\
			\bm \Gamma_{\theta}(t_{N}), & t_{N}\le t\le T.
		\end{array}\right.
	\end{equation}
	This construction preserves the FM loss while reducing the smoothing loss (see Appendix \ref{app:smoothing-loss}).
	Therefore, in practice, we evaluate the smoothing regularization using $\tilde{\bm\Gamma}_{\theta}$:
	\begin{equation}\label{equ:smooth_reg}
		\begin{aligned}
			\tilde{\mathcal{L}}_{\mathrm{S}} & = \frac{1}{T}\int_{0}^{T}\left\Vert \frac{\partial\tilde{\bm \Gamma}_{\theta}(t)}{\partial t}\right\Vert ^{2}\,\mathrm{d}t\\
			& = \frac{1}{T}\sum_{n=1}^{N-1}\frac{\left\Vert \bm \Gamma_{\theta}(t_{n+1})-\bm \Gamma_{\theta}(t_{n})\right\Vert ^{2}}{t_{n+1}-t_{n}}.
		\end{aligned}
	\end{equation}
	This design ensures that the regularization captures the intrinsic temporal 
	smoothness, while avoiding the need to compute second-order derivatives 
	$\frac{\partial^{2}\bm \Gamma_{\theta}(t)}{\partial t \, \partial \theta}$ during training. Moreover, in the final output, we replace $\bm \Gamma_{\theta}$ with $\tilde{\bm \Gamma}_{\theta}$ to improve the stability of the learned results.
	
	Besides the smoothing loss, we introduce a balance regularization term 
	to prevent degenerate solutions in which only a subset of the $K$ distributions 
	is effectively utilized, while others are rarely selected (i.e., there exists $k\in\{1,\ldots,K\}$ such that 
	$\gamma_{\theta}^{k}(t) \approx 0$ for most $t$).
	This term measures the deviation of the empirical average of $\bm \Gamma_\theta(t)$ from a balanced usage of all components 
	via the Kullback--Leibler divergence:
	\begin{equation*}
		\mathcal{L}_{\mathrm{B}} 
		= \sum_{k=1}^{K} K^{-1} \log \frac{K^{-1}}{\bar{\gamma}_{\theta}^{k}},
	\end{equation*}
	where $\bar{\gamma}_{\theta}^{k}=N^{-1} \sum_{n=1}^{N} \gamma_{\theta}^k(t_n)$.
	It can be verified that $\mathcal{L}_{\mathrm{B}}$ attains its minimum when 
	$\bm \Gamma_{\theta}(t) \equiv (K^{-1},\ldots,K^{-1})^\top$.
	If a particular distribution $\mathcal{P}_k$ is rarely selected, i.e., 
	$\gamma_{\theta}^{k}(t_n) \approx 0$ for all $\{t_n\}$, then 
	$\bar{\gamma}_{\theta}^{k} \to 0$, and hence 
	$\mathcal{L}_{\mathrm{B}} \to \infty$. Therefore, incorporating 
	this regularization term encourages all components to be sufficiently utilized 
	and avoids degenerate solutions.
	
	\subsection{~Training algorithm}
	
	Based on the above discussions, the proposed flow matching-based segmentation 
	method is summarized in Algorithm~\ref{alg:flow_matching},
    assuming that the number of components \(K\) is given. When \(K\) is unknown, it can be selected from a candidate set based on the validation log-likelihood and segmentation stability. In particular, \(K\) can be chosen when further increasing it yields no substantial improvement in the validation log-likelihood. Further details and numerical results are provided in Appendix~\ref{app:training-details}.
	
	In our implementation, the smoothing regularization weight is set to 
	$\lambda_{\mathrm{S}} = 10^{-5}$. The balance regularization weight 
	$\lambda_{\mathrm{B}}$ is scheduled during training: it is set to $0.1$ in the 
	first half of the training epochs to prevent degenerate solutions, and then 
	set to $0$ in the remaining epochs to further refine the model. This strategy 
	yields satisfactory performance in our experiments.

	\begin{algorithm}[htbp]
		\caption{Flow Matching-Based Segmentation}
		\label{alg:flow_matching}
		\begin{algorithmic}[1]
			\STATE Initialize neural networks $\bm \Gamma_{\theta}$ and $\bm U_{\theta}$
			\WHILE{not converged}
			\STATE Sample a mini-batch of indices $\mathcal{B} = \{n_1,\ldots,n_B\}$ from $\{1,\ldots,N\}$
			\STATE For each $n \in \mathcal{B}$, sample $s_n \sim \mathcal{U}(0,1)$ and $x_{t_n}^0 \sim \mathcal{N}(0,I)$
			\STATE Compute $\bm x_{t_n}^{s} = H(\bm x_{t_n}^0, \bm x_{t_n}, s_n)$ for each $n\in\mathcal B$
			
			\STATE Compute the mini-batch losses:
			{
			\[
			\hat{\mathcal{L}}_{\mathrm{FM}}
			= \frac{1}{B} \sum_{n \in \mathcal{B}} \sum_{k=1}^{K}
			\gamma_{\theta}^{k}(t_n)
			\left\Vert
			u_{\theta}^{k}(\bm x_{t_n}^{s},s_n)
			- (\bm x_{t_n} - \bm x_{t_n}^{0})
			\right\Vert^{2}
			\]
			}
			\[
			\hat{\tilde{\mathcal{L}}}_{\mathrm{S}} 
			= \frac{N}{B T} \sum_{n \in \mathcal{B}\setminus \{N\}} 
			\frac{
				\left\Vert \bm \Gamma_{\theta}(t_{n+1}) - \bm \Gamma_{\theta}(t_n) \right\Vert^{2}
			}{t_{n+1} - t_n}
			\]
			\[
			\hat{\mathcal{L}}_{\mathrm{B}} 
			= \sum_{k=1}^{K} K^{-1} 
			\log \frac{K^{-1}}{\frac{1}{B} \sum_{n \in \mathcal{B}} \gamma_{\theta}^{k}(t_n)}
			\]
			
			\STATE Update parameters:
			\[
			\theta \leftarrow \theta - \eta \, 
			\nabla_{\theta} \big(
			\hat{\mathcal{L}}_{\mathrm{FM}} 
			+ \lambda_{\mathrm S} \hat{\tilde{\mathcal{L}}}_{\mathrm{S}} 
			+ \lambda_{\mathrm B} \hat{\mathcal{L}}_{\mathrm{B}}
			\big)
			\]
			where $\eta>0$ denotes the learning rate
			\ENDWHILE
			
			\STATE Refine $\bm \Gamma_{\theta}$ by setting $\bm \Gamma_{\theta} \leftarrow \tilde{\bm \Gamma}_{\theta}$ according to~\eqref{eq:refined-gamma}
			\RETURN $\bm \Gamma_{\theta}$, $\bm U_{\theta}$ and the segmentation result
			\[
			\mathcal{T}_k = \{\, t \mid \arg\max_{l} \gamma_{\theta}^{l}(t) = k \,\}
			\]
			for $k=1,\ldots,K$
		\end{algorithmic}
	\end{algorithm}
	
		\subsection{~Comparison with related methods}
		Classical clustering methods, such as K-means and fuzzy C-means \cite{huang2016time,paparrizos2017fast,hoppner1999fuzzy,song2019new}, have been used in complex physical systems to identify representative physical states and recurrent dynamical patterns from observational data \cite{fernex2021cluster,kim2011pattern,falkena2020revisiting}. However, they usually treats observations as unordered samples and therefore does not directly encode the temporal persistence of physical regimes. In contrast, the proposed framework is designed to recover temporally persistent regimes from high-dimensional and non-Gaussian physical observations.
		
        Compared with HMM- and Markov state model (MSM)-based approaches, our method is designed primarily for 
flexible segmentation rather than explicit dynamical modeling. HMMs and MSMs provide 
a principled framework for describing state-transition dynamics and estimating kinetic 
quantities, but typically require a prescribed discrete-state structure together with 
Markovian transition dynamics and, in the case of HMMs, state-dependent emission models. 
These assumptions can become restrictive when the observations are high-dimensional, 
non-Gaussian, noisy, or only indirectly related to the underlying Markovian dynamics. 
In contrast, our framework does not explicitly construct a transition model or require 
the observed process itself to be Markovian. Instead, FM is used to flexibly 
represent complex regime-dependent observation distributions, while a temporally 
regularized membership function identifies persistent segmentation and transition events. 
This separation between distribution modeling and temporal segmentation makes the proposed 
framework particularly suitable for identifying metastable regimes from complex 
high-dimensional observations. The resulting segmentation may serve as a starting point for constructing
and validating reduced dynamical models for subsequent kinetic analysis.

		Horenko et al. developed a variational finite element framework for segmenting non-stationary time series, which has been applied to multidimensional and meteorological physical time series \cite{horenko2010finite,horenko2010clustering,marchenko2018towards}. The present work is closely related to this variational segmentation framework. Both approaches share several key ideas, including the use of variable separation to model non-stationary distributions, the application of Jensen's inequality to derive mixture-based error bounds, and the incorporation of temporal smoothing regularization.
		However, the original framework requires that different distributional regimes can be characterized and distinguished by a small set of manually prescribed low-dimensional statistical summaries, such as means, variances, subspace structures, or higher-order moments. In practice, especially for high-dimensional and non-Gaussian data, such features are often difficult to specify a priori and may fail to capture the full distributional complexity. In contrast, the proposed framework provides a complete and accurate characterization of the distribution of each segment without relying on manually prescribed low-dimensional summary statistics, making it well-suited for complex high-dimensional settings.
		
		Deep generative models have recently been used to model complex distributions and dynamical trajectories in physical systems, including the learning of metastable representations, molecular conformations, and state transitions \cite{wang2025energy,zhang2024flow,baldan2026physics}. However, existing generative models are often designed for trajectory generation and transition modeling \cite{wu2018deep,ruhling2023dyffusion,naiman2024utilizing}, and direct applications to non-stationary time series segmentation remain limited. The main contribution of this work is to introduce FM for time series segmentation in complex physical systems. Without explicitly constructing the physical evolution equation, the proposed framework uses FM to represent complex non-Gaussian regime distributions through the averaged velocity fields induced by stochastic paths, and computes the state probability density function in a self-supervised manner, while recognizing the temporal evolution of metastable state switching through a regularized membership function. In addition, the FM formulation allows the discrepancy between the model and the true distribution to be quantified via the $L^2$ error of the velocity field, leading to a simple and tractable training objective.
		
		Moreover, our approach is also closely related to the classifier-free guided flow method \cite{zheng2023guided}, as both aim to learn conditional generative models without explicit class labels. In our case, the conditioning variable is time, and the corresponding conditional velocity fields are inferred directly from data. In contrast to existing approaches, the proposed variable-separated velocity field model explicitly yields temporal segmentation, allowing for direct identification of change points and offering improved interpretability. 

\section{Connection to metastability in Markov processes}
\label{sec:metastable}

The proposed method does not assume a specific form of the underlying dynamics, nor does it explicitly construct a dynamical model such as a transfer operator or infinitesimal generator. Its output should therefore be interpreted primarily as a segmentation into persistent regimes rather than as a complete kinetic model. Nevertheless, the framework is particularly well suited to systems whose underlying dynamics can be described by a metastable Markov process. In such systems, the identified regimes and transition events can provide a basis for subsequent kinetic analysis and reduced dynamical modeling.

Metastable Markov processes are characterized by a separation of time scales: the process rapidly relaxes toward a local quasi-equilibrium within each metastable state, remains there for a relatively long time, and only rarely transitions to another metastable state~\cite{schutte1999direct,schutte2003biomolecular,prinz2011generation}. Consequently, observations generated within a metastable state exhibit an approximately stable local distribution over extended time intervals, whereas transitions between such distributions occur infrequently. This behavior closely matches the assumptions underlying our segmentation framework: the FM components flexibly characterize the potentially high-dimensional and non-Gaussian distributions associated with persistent regimes, while the temporal regularization of $\bm{\Gamma}_\theta(t)$ favors persistent assignments and suppresses spurious rapid switching. The resulting segmentation can therefore naturally reflect the metastable structure of the underlying Markov process.

Classical approaches to metastability, such as MSM-based methods, explicitly construct a Markovian dynamical model from the observed state representation and can subsequently estimate kinetic quantities such as relaxation time scales and transition pathways~\cite{prinz2011generation,prinz2011markov}. Their direct application, however, becomes challenging when the underlying state is only partially observed or the observations are strongly contaminated by noise, since the observed process may no longer admit an accurate Markovian description in the chosen representation. In contrast, our method does not require the observed process itself to be Markovian or explicitly estimate its transition dynamics. It can therefore identify persistent regimes from noisy or incomplete observations of an underlying metastable Markov process, providing a data-driven state decomposition that may subsequently be used for more detailed dynamical analysis.   
	
	\section{Experiments}
	\label{sec:Results}
	In this section, we present several numerical examples to demonstrate the effectiveness of the proposed FM-based segmentation method. First, we evaluate its robustness on time series generated from Langevin dynamics with multiple metastable regimes under different noise levels. Next, we consider a synthetic non-Gaussian time series, highlighting the ability of the proposed method to identify distributional changes that cannot be distinguished by low-order statistics. Finally, we apply the proposed method to molecular dynamics simulation data of alanine dipeptide, thereby assessing its applicability to high-dimensional time series arising from realistic physical systems. In all examples, we normalize the time input $t$ using
\(t:=(t-t_{\min})/(t_{\max}-t_{\min})\), where \(t_{\min}\) and \(t_{\max}\) are the
original timestamps of the first and last training frames,
respectively. This transformation maps the training timestamps
to \([0,1]\).

To assess the performance of the proposed method, we use different evaluation criteria depending on whether the reference segmentation is available. For the synthetic non-Gaussian time series, the true regime label $y_t$ at each time point is known by construction. We therefore report the segmentation accuracy and the normalized confusion matrix. The segmentation accuracy is defined as
$$
\mathrm{Accuracy}
=
\frac{1}{N}
\sum_{t=1}^{N}
\mathbf{1}(\hat{y}_t = y_t),
$$
where $\mathbf{1}(\cdot)$ denotes the indicator function. The normalized confusion matrix is defined by
$$
C_{ij}
=
\frac{
\sum_{t=1}^{N}
\mathbf{1}(y_t=i,\hat{y}_t=j)
}{
\sum_{t=1}^{N}
\mathbf{1}(y_t=i)
},
$$
such that $C_{ij}$ represents
$$
\mathbb{P}(\text{predicted label}=j
\mid
\text{reference label}=i).
$$

For the other two examples, the true segmentation is unavailable. We therefore construct a reference metastable-state description using MSMs~\cite{swope2004describing,noe2007hierarchical} combined with Robust Perron Cluster Analysis (PCCA+)~\cite{roblitz2013fuzzy}. This analysis provides the PCCA+ membership vector $\bm m_t=(m_{t,1},\ldots,m_{t,K})\in\mathbb{R}^K$ at each time point and the corresponding transition events between metastable states. For the Langevin system with multiple metastable regimes, the MSM/PCCA+ reference is constructed from the noise-free observations. Based on this reference, we report the following statistics: (i) the segmentation accuracy the normalized confusion matrix, with the reference label defined as $y_t=\arg\max_i (m_{t,i})$; (ii) the F1 score for transition-event matching, which measures the agreement between the transitions detected by our method and those identified by PCCA+; and (iii) the PCCA+ membership consistency, quantified by the mean and variance of $\{m_{t,\hat y_t}\}$:
\[
\mathrm{Mean}
=
\frac{1}{|\mathcal T|}\sum_{t\in\mathcal T} m_{t,\hat y_t},
\qquad
\mathrm{Variance}
=
\frac{1}{|\mathcal T|}\sum_{t\in\mathcal T}
\left(
m_{t,\hat y_t}-\mathrm{Mean}
\right)^2.
\]
Ideally, the latter has a mean close to $1$ and a standard deviation close to $0$, indicating that the predicted segments are consistently assigned to the corresponding metastable states. Thus, the membership consistency and transition-event F1 score evaluate the agreement with the reference metastable-state assignments and transition events, respectively. Detailed definitions of these metrics are provided in Appendix~\ref{app:Pecision-Recall}.

    To benchmark the proposed method, we compare its performance with the following baselines:
	
	\begin{itemize}
		\item Finite Element Method-based Clustering (FEMC) \cite{horenko2010finite}: Formulates time series segmentation as the minimization of a regularized averaged clustering functional, where time-dependent membership functions are constrained on the probability simplex and temporal persistence is enforced through a Tikhonov-type smoothing regularization.
		
		\item Normalizing-flow Mixture Model based Hidden Markov Model (NMM-HMM) \cite{ghosh2020robust}: Extends the classical HMM framework by replacing Gaussian parametric models with mixtures of normalizing flows, enabling likelihood-based inference with non-Gaussian state-dependent distributions.
		
		\item Onion Clustering \cite{becchi2024layer}: Extract statistically relevant regimes through an iterative histogram-based clustering procedure. At each iteration, the dominant state is identified by fitting a Gaussian peak to the highest-density region of the empirical distribution, after which the corresponding samples are removed to identify remaining states.
	\end{itemize}

	In Onion Clustering, predicted labels are directly provided by the algorithm. In the proposed method and FEM-based clustering, labels are determined by $\hat y_t=\arg\max_k \gamma_k(t)$. For the NMM-HMM, labels are obtained from the most likely state sequence computed using the Viterbi algorithm. Before computing the accuracy, predicted labels are reordered and the permutation yielding the highest accuracy is selected.
	In addition, we fix the number of segments \(K\) for all methods except Onion
Clustering, which determines it automatically. Considering that the number of regimes identified by Onion
clustering did not exceed the number prescribed for the
other methods in all experiments, we padded the its output with empty segments to enable comparison
using the same evaluation metrics. In Appendix~\ref{app:training-details}, we further discuss how to select the value of $K$ for the proposed method using cross-validation.
	
	Hyperparameter settings for both the network architecture and training for the aforementioned methods are provided in Appendix~\ref{app:model-details}. All computational simulations were performed on a personal laptop equipped with an Intel(R) Core(TM) Ultra 7 265K processor and an NVIDIA GeForce RTX 5070 Ti GPU.
	
	\subsection{~Noisy observations of Langevin dynamics}\label{sec:ex1}
	
	We first consider two- and three-dimensional Langevin dynamical systems with noisy observations. Langevin dynamics is a standard model for stochastic motion on complex potential landscapes and is widely used to describe thermally driven molecular and nonequilibrium dynamical systems \cite{lickert2021data}. Specifically, the observed time series \(\bm x_t\) are given by
	\begin{equation}\label{eq:langevin-dynamics}
		\bm x_t
		=
		\bar{\bm x}_t+\bm \eta_t,\quad \bm \eta_t\sim\mathcal N(0,\sigma^2\bm I),
	\end{equation}
	where \(\bar{\bm x}_t\) denotes the simulated trajectory generated by the Langevin dynamics. In our experiments, we take the trajectory data from \cite{becchi2024layer} as \(\bar{\bm x}_t\). The additional Gaussian observational noise \(\bm\eta_t\) is introduced to obscure the underlying regime structures and induce substantial overlap between neighboring metastable states.
	
\begin{figure}[t]
			\centering
			\refstepcounter{figure}
			\includegraphics[width=0.7\textwidth]{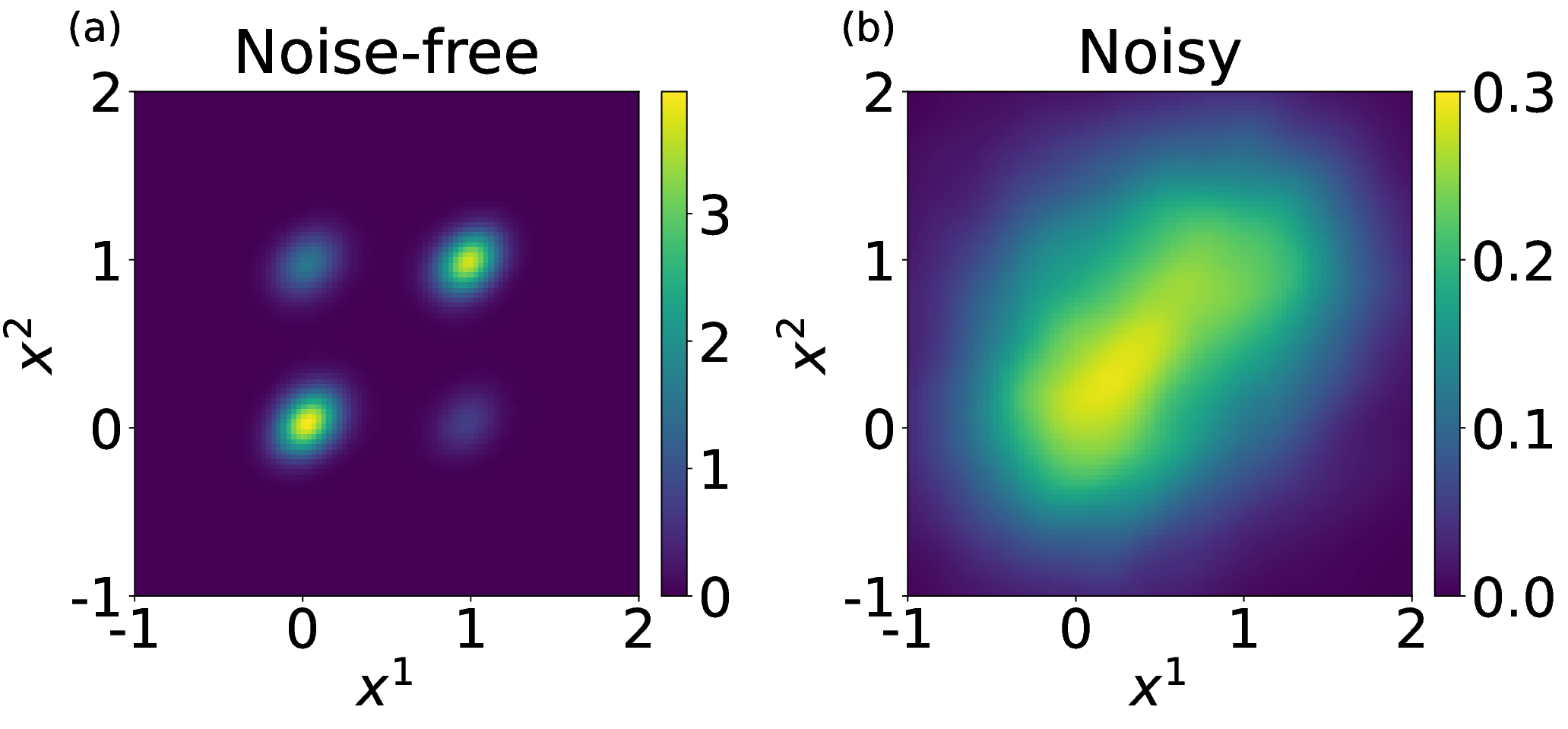}
            
            \vspace{0.45cm}
            
			\parbox[c]{15.0cm}{\footnotesize{\bf Fig.~2.} Distributions of the two-dimensional simulated data from \eqref{eq:langevin-dynamics} estimated via kernel density estimation, where $\bm x^1$ and $\bm x^2$ denote the two components of $\bar{\bm x}_t$ or $\bm {x}_t$. (a) Distribution of the noise-free trajectories $\bar{\bm x}_t$; (b) Distribution of the noisy observations $\bm x_t$ with $\sigma=0.5$.}
			\label{fig:2d_kde}
		\end{figure}

	In this setting, the noisy observations \(\bm x_t\) are used for segmentation, while the reference regime labels used for accuracy evaluation are obtained by applying PCCA+ to the noise-free trajectories of \(\bar{\bm x}_t\). As illustrated in Fig.~\ref{fig:2d_kde}, the observational noise substantially blurs the underlying metastable structure and increases the overlap between neighboring regimes, making the segmentation task more challenging. This example therefore tests whether a segmentation method can identify the underlying metastable state structure when the potential wells are blurred by observational noise.
    
	\begin{figure}[!h]
		\centering
		\refstepcounter{figure}
		\includegraphics[width=15.0cm]{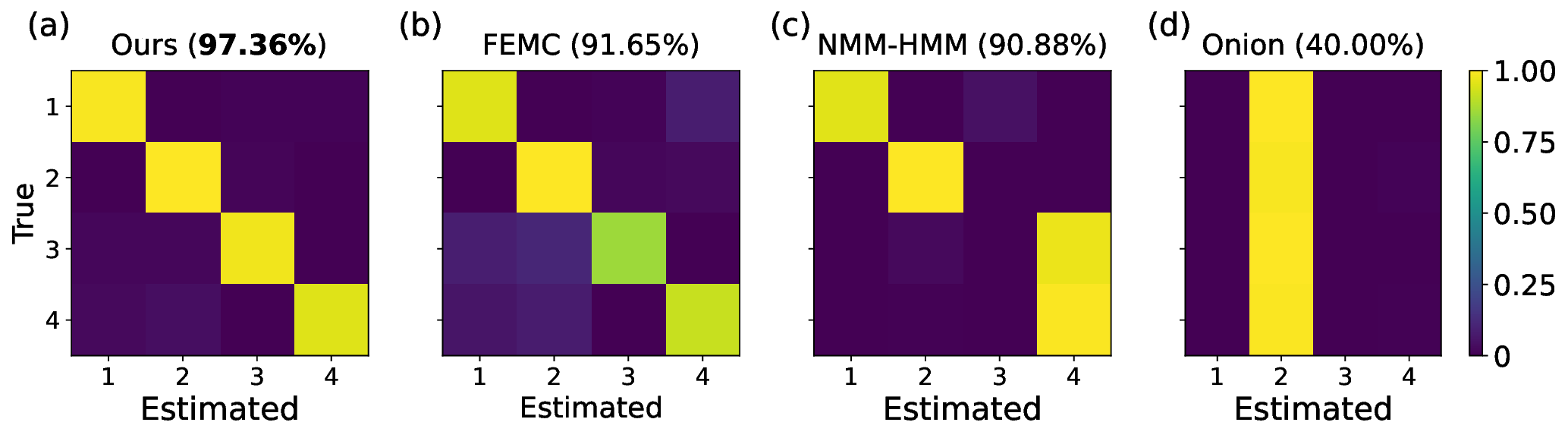}
        
        \vspace{0.3cm}
        
		\includegraphics[width=15.0cm]{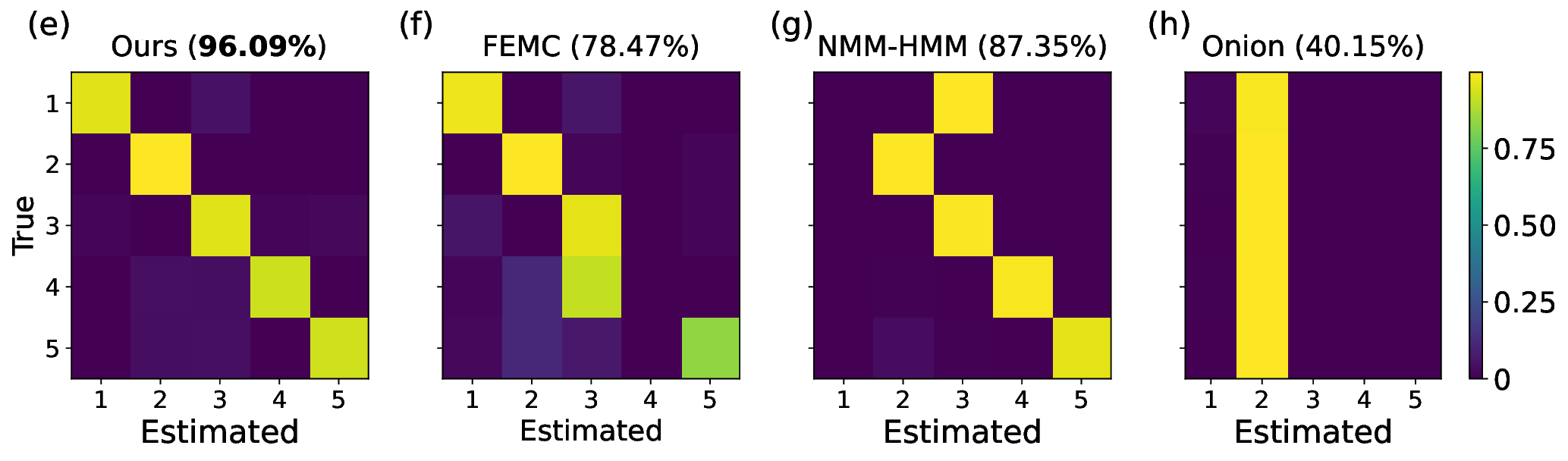}

        \vspace{0.45cm}
        
		\parbox[c]{15.0cm}{\footnotesize{\bf Fig.~3.} Normalized confusion matrices of the segmentation results for the Langevin dynamics example, obtained using the proposed method, FEMC, NMM-HMM, and Onion clustering, with the noise standard deviation set to \(\sigma = 0.5\). Each subtitle presents the accuracy value associated with each method, where best results are highlighted in bold font. (a-d) \(d = 2\) case; (e-h) \(d = 3\) case.}
		\label{fig:ex1_confusion}
	\end{figure}
	
	\begin{figure}[!h]
		\centering
		\refstepcounter{figure}
		\includegraphics[width=0.425\textwidth]{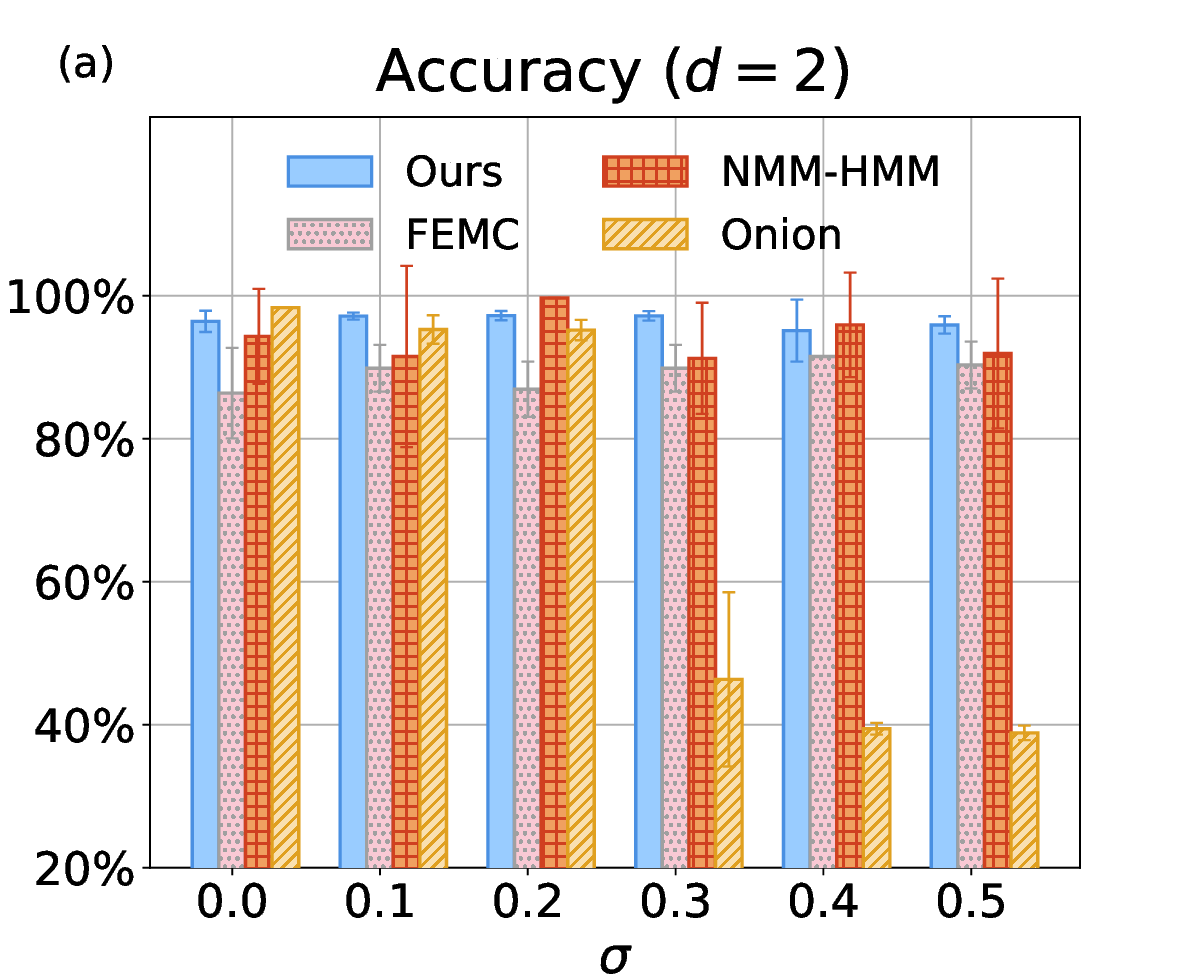}
		\includegraphics[width=0.425\textwidth]{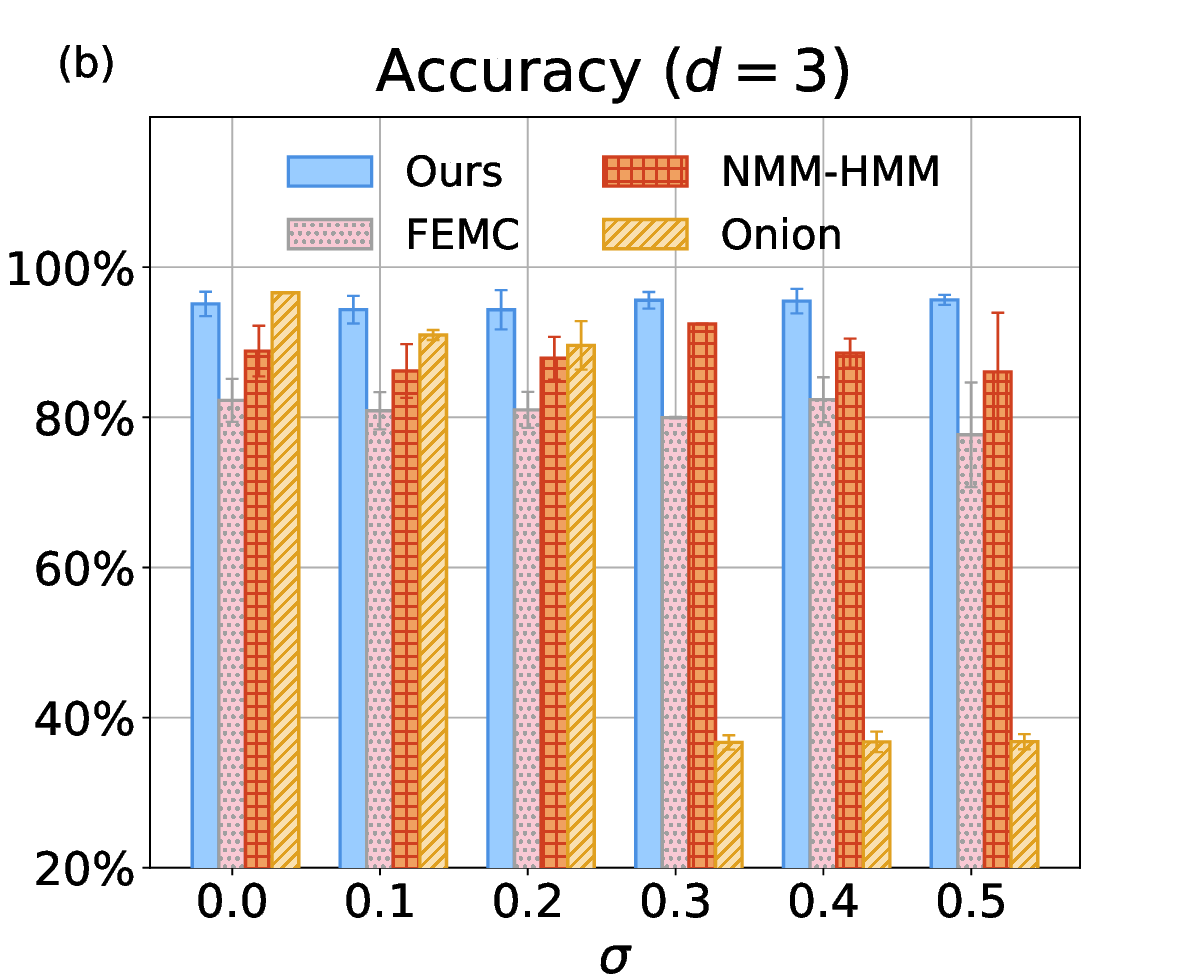}

        \vspace{0.45cm}
        
		\parbox[c]{15.0cm}{\footnotesize{\bf Fig.~\thefigure.} Comparison of segmentation accuracy for the Langevin dynamics example, obtained by different methods under  noise levels. The bars represent the mean accuracy over five independent runs, and the error bars indicate the corresponding standard deviations. (a) \(d = 2\) case; (b) \(d = 3\) case.}
		\label{fig:onion2d_acc}
	\end{figure}
	
	\cref{fig:ex1_confusion} reports the normalized confusion matrices obtained by all the methods with \(\sigma=0.5\) for both the \(d=2\) and \(d=3\) cases. Across both dimensions, the proposed FM-based method produces strongly diagonal-dominant matrices and achieves the highest accuracy, demonstrating its ability to accurately identify the metastable regimes even in the presence of substantial observational noise. FEMC and NMM-HMM also capture the main regime structure, but exhibit more noticeable off-diagonal errors, particularly in the case of $d=3$. In contrast, Onion clustering shows significant mismatch with the PCCA+ reference labels, indicating that its histogram-based procedure is more sensitive to noise-induced overlap between regimes. 
	
	To further validate robustness under varying noise levels, the segmentation accuracies of the four methods are reported in \cref{fig:onion2d_acc}. It can be observed that the proposed FM-based method maintains consistently high accuracy across both the \(d = 2\) and \(d = 3\) cases over the entire range of noise levels. FEMC and NMM-HMM remain competitive in low and moderate noise conditions, but their performance gradually deteriorates as the noise level increases, particularly in the \(d = 3\) case. In contrast, the performance of Onion clustering method degrades substantially when \(\sigma \geq 0.3\). This phenomenon is consistent with the observation that strong observational noise can obscure the dominant density peaks in the empirical distribution, thereby reducing the reliability of the histogram-based clustering procedure. Overall, the comparison indicates that the proposed method provides more stable and accurate segmentation as the dimensionality and number of regimes increase.

    \begin{figure}[!h]
		\centering
		\refstepcounter{figure}
		\includegraphics[width=0.425\textwidth]{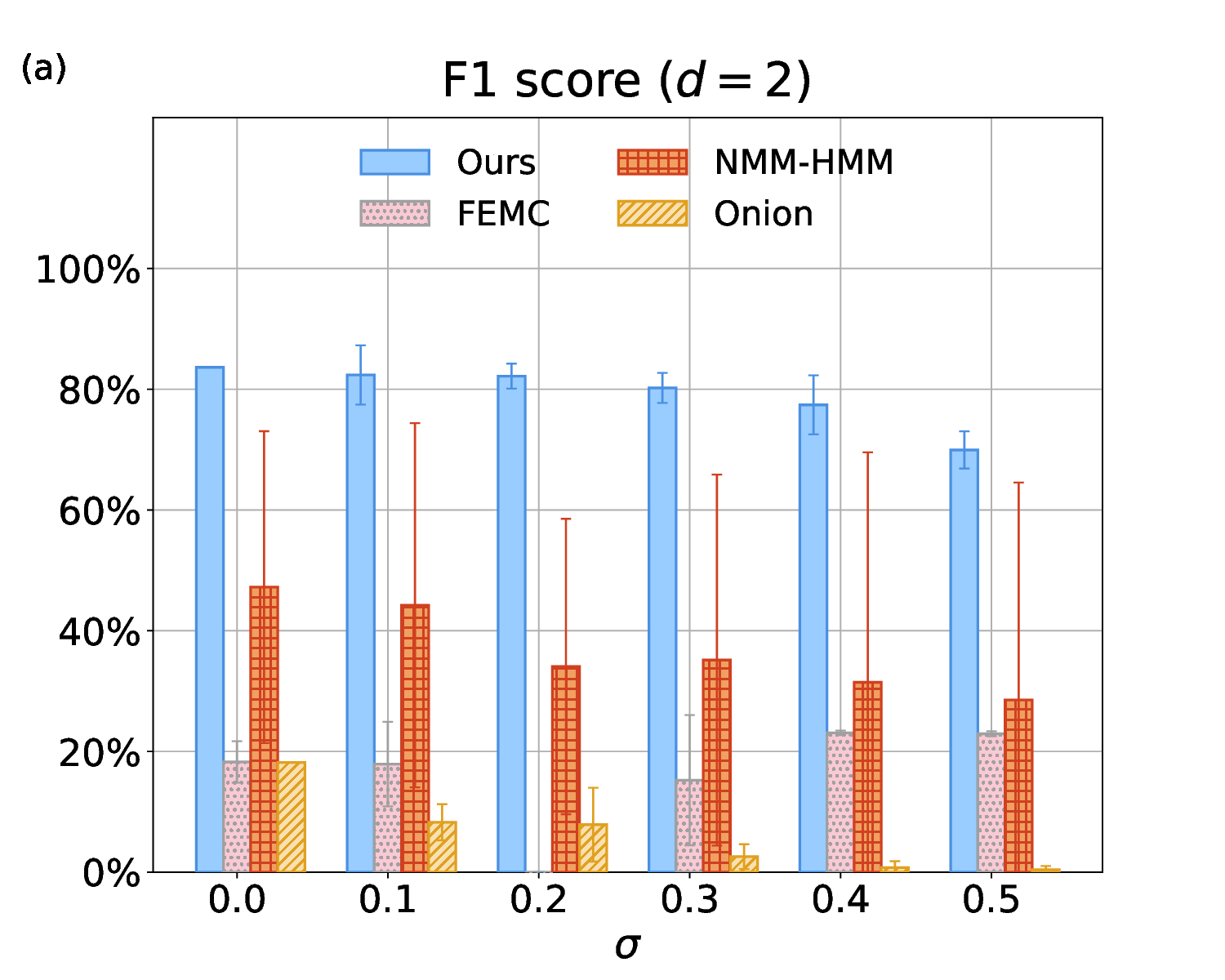}
		\includegraphics[width=0.425\textwidth]{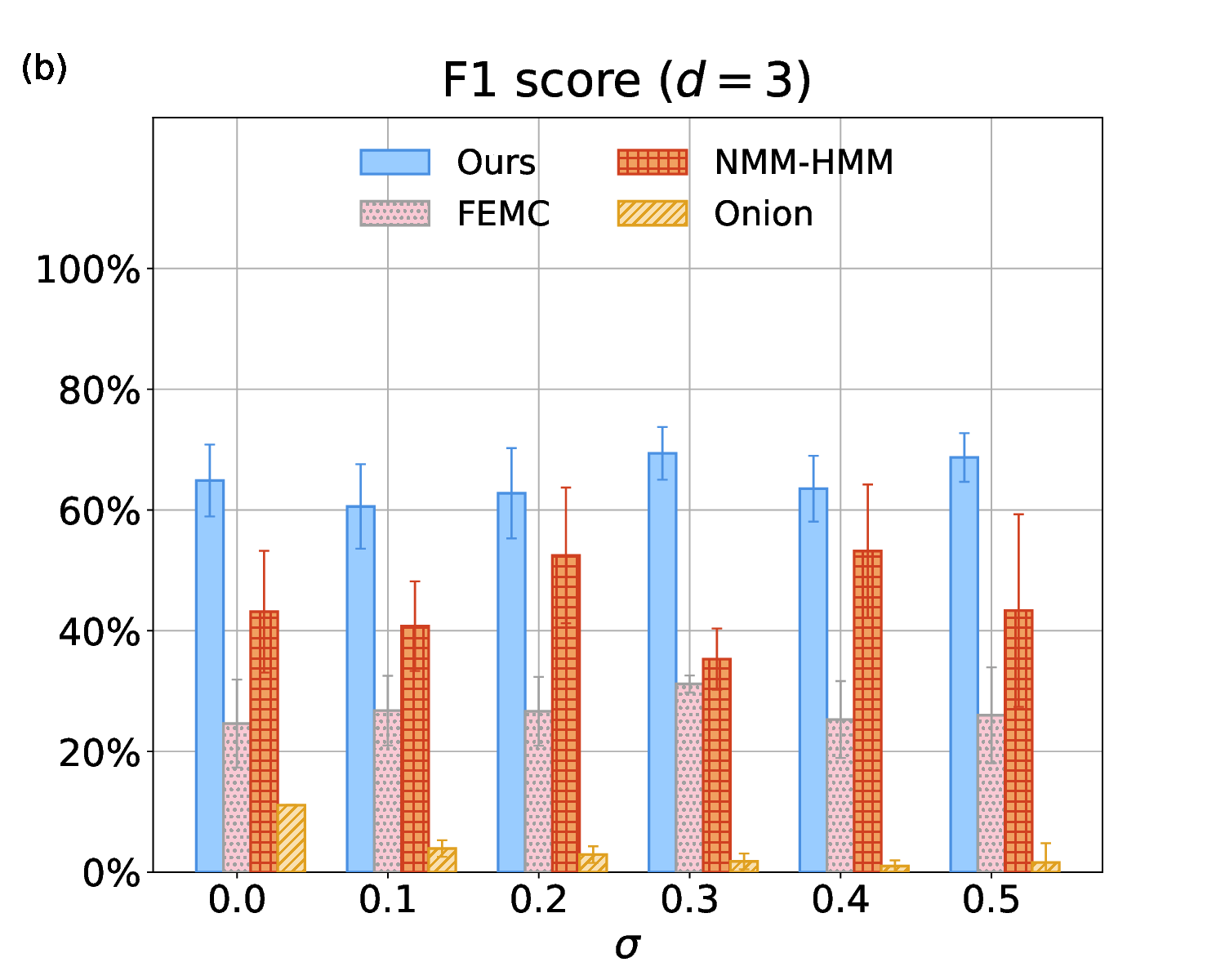}
        
        \vspace{0.45cm}
        
		\parbox[c]{15.0cm}{\footnotesize{\bf Fig.~\thefigure.} F1 scores for the accuracy of transition-event detection in the Langevin dynamics example under varying noise levels: (a) $d=2$ and (b) $d=3$. The bars show the mean F1 scores over five independent runs, and the error bars indicate the corresponding standard deviations.}
		\label{fig:onion2d_f1}
	\end{figure}

    To identify whether different methods can correctly recognize transition-events under various noise levels, the F1 score of the four methods is reported for both the $d = 2$ and $d = 3$ cases in \cref{fig:onion2d_f1}.~~The comparison shows that the proposed FM-based method consistently achieves the highest F1 score at every noise level in both the $d = 2$ and $d = 3$ cases, and its degradation with increasing noise is the mildest among all competitors. Even at the largest noise level $\sigma = 0.5$, its  F1 score remains close to the noise-free value. The effect of a broader range of observational noise levels on segmentation accuracy is further investigated in Appendix~\ref{app:Ablation}. NMM-HMM and FEMC exhibit a significant performance drop. Although they maintain some stability under various noise, their variance is relatively large, leading to inaccurate identification of true metastable state transitions. In sharp contrast, Onion yields F1 score close to zero over almost the entire range of noise levels, indicating its poor agreement with the PCCA+
reference transition events once noise is present. In addition, the error bars of our method are the shortest among the four methods, showing that its superior accuracy is accompanied by a low run-to-run variability and hence a robust and reproducible segmentation. The results demonstrate that the FM-based segmentation method exhibits the best state-transition detection capability across different noise levels and data dimensions, with good noise robustness and experimental stability, indicating that it can more effectively identify state changes in complex time series.

     \begin{figure}[!h]
		\centering
		\refstepcounter{figure}
		\includegraphics[width=0.425\textwidth]{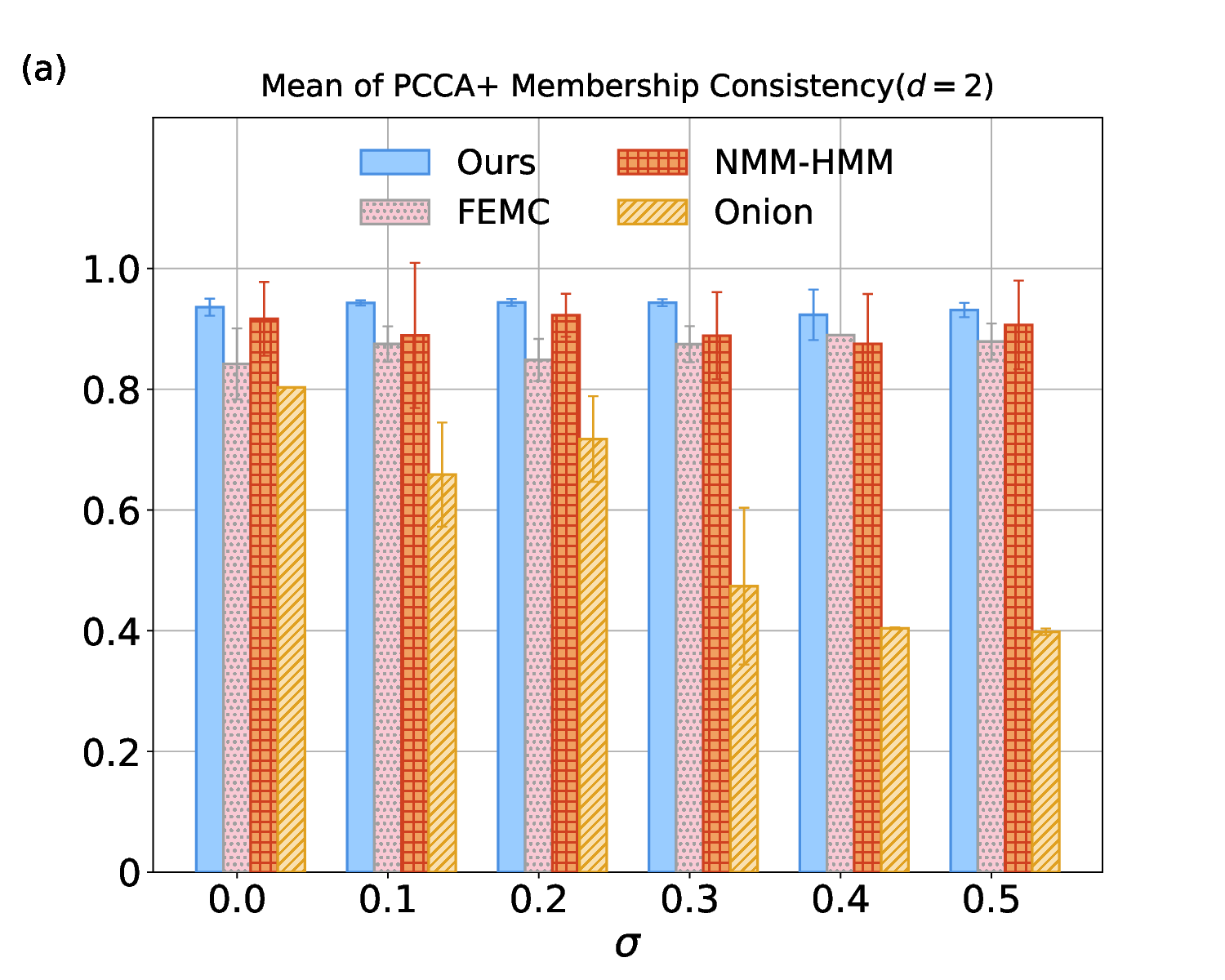}
		\includegraphics[width=0.425\textwidth]{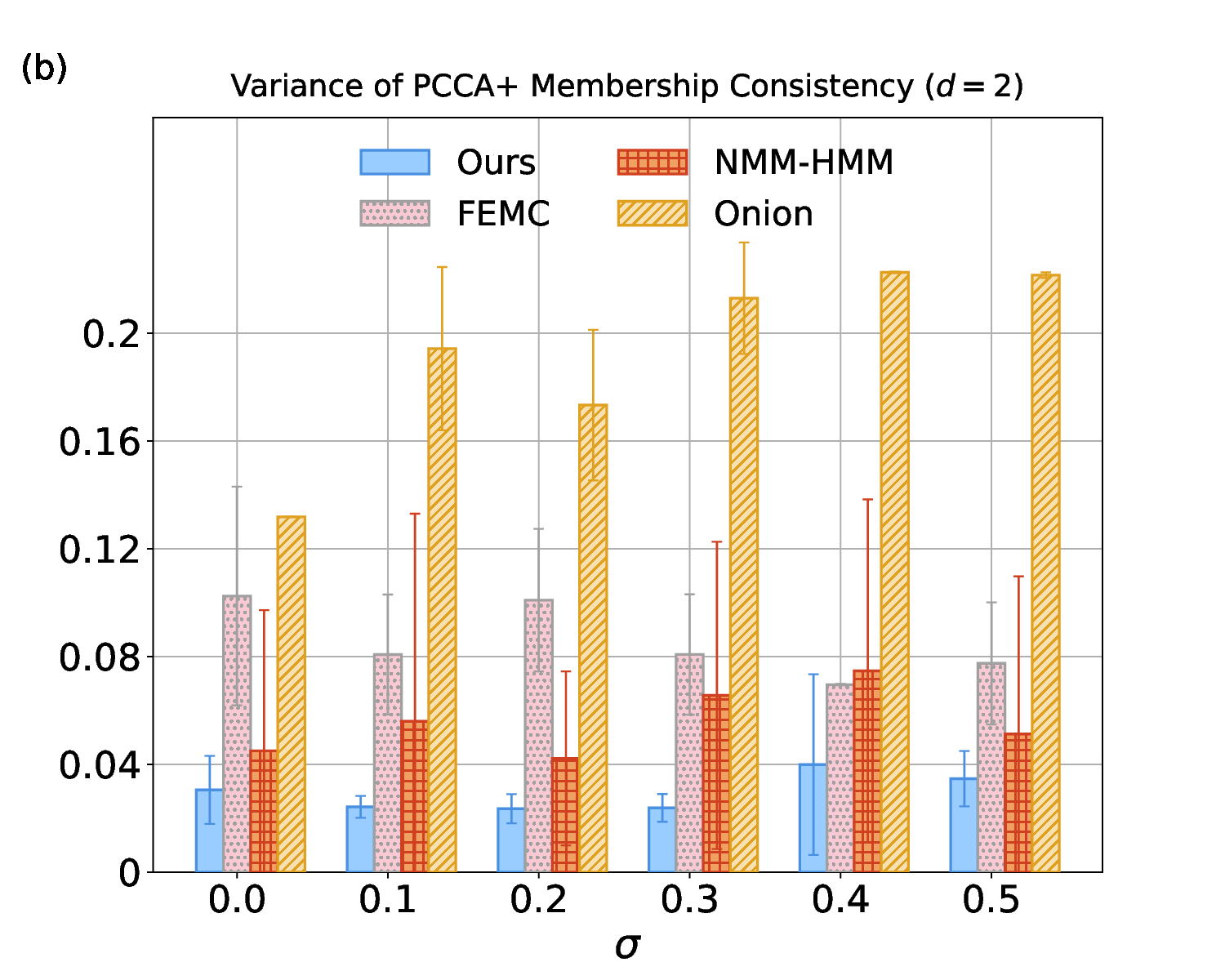}
        
        \vspace{0.45cm}
        
		\parbox[c]{15.0cm}{\footnotesize{\bf Fig.~\thefigure.} PCCA+ membership consistency for the Langevin dynamics example with $d=2$ under varying noise levels ($\sigma$). (a) Mean consistency and (b) variance. Bars are averaged over five independent runs, and error bars denote standard deviations.}
		\label{fig:onion2d_MeanandStd}
	\end{figure}

    \begin{figure}[!h]
		\centering
		\refstepcounter{figure}
		\includegraphics[width=0.425\textwidth]{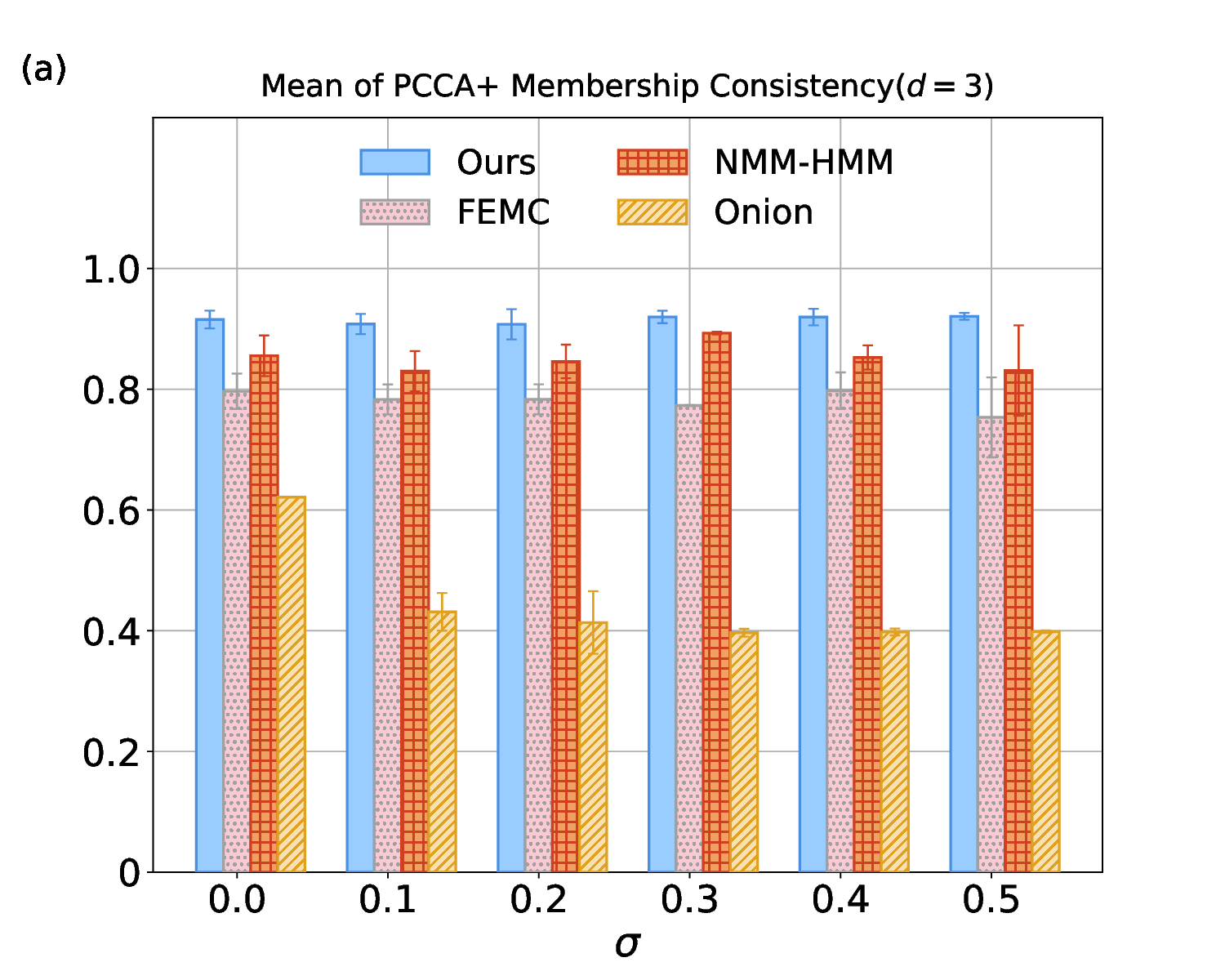}
		\includegraphics[width=0.425\textwidth]{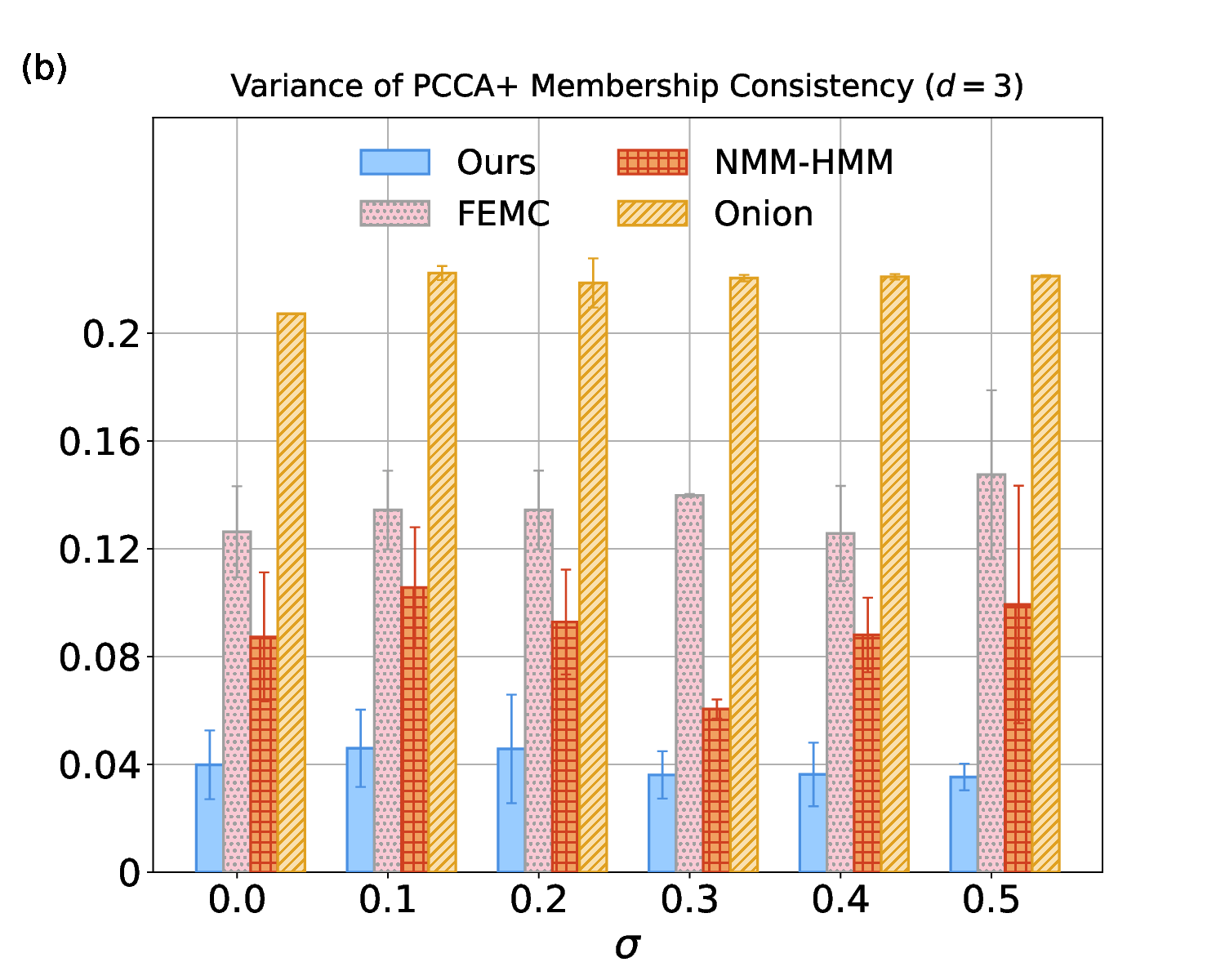}
        
        \vspace{0.45cm}
        
		\parbox[c]{15.0cm}{\footnotesize{\bf Fig.~\thefigure.} PCCA+ membership consistency for the Langevin dynamics example with $d=3$ under varying noise levels ($\sigma$). (a) Mean consistency and (b) variance. Bars are averaged over five independent runs, and error bars denote standard deviations.}
		\label{fig:onion3d_MeanandStd}
	\end{figure}
    To assess the agreement between the regimes identified by the different methods and the ground-truth states under varying noise levels, the PCCA+ membership consistency of the four methods is reported for both the $d = 2$ and $d = 3$ cases in \cref{fig:onion2d_MeanandStd} and \cref{fig:onion3d_MeanandStd}, respectively. The comparison shows that the FM-based segmentation method consistently achieves the highest PCCA+ membership consistency together with the smallest variance, indicating the most stable numerical results and the least sensitivity to noise. 
    NMM-HMM and FEMC also maintain relatively high consistency, although their overall performance remains slightly below that of our method. 
    By contrast, Onion exhibits the lowest consistency, which decreases steadily as the noise level increases, revealing a markedly higher sensitivity to noise. 
    Overall, the FM-based segmentation method is the most stable and reliable across all noise levels considered.

    We further investigate the effect of data size by training the model on subsampled datasets of different sizes. As shown in Appendix~\ref{app:Ablation}, the segmentation performance generally decreases as the amount of available data is reduced, while the proposed method maintains high accuracy even with substantially subsampled data when the states are well separated.

    These results suggest that the proposed FM-based method yields more
accurate time-series segmentation, with the identified metastable regimes
and transition events showing closer agreement with the PCCA+ reference.

	\subsection{~Non-Gaussian time series}\label{sec:ex2}
\begin{figure}[t]
		\centering
		\refstepcounter{figure}
		\includegraphics[width=15.0cm]{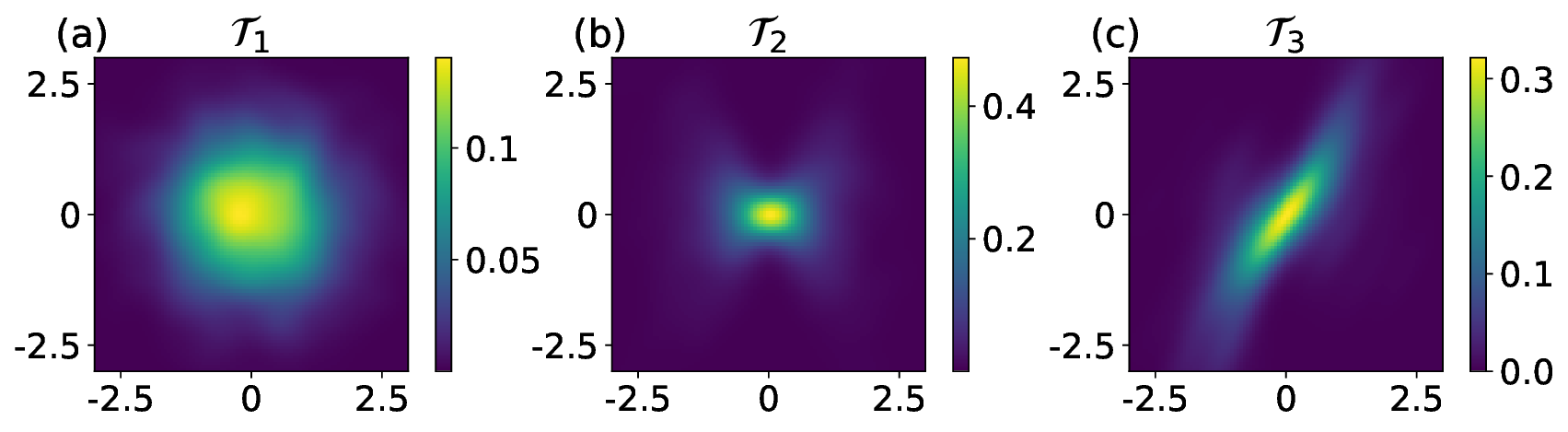}
		\parbox[c]{15.0cm}{\footnotesize{\bf Fig.~\thefigure.} (a–c) Probability density functions of the distributions associated with the three regimes defined in \eqref{eq:nonGaussian}.}
		\label{fig:toy_data}
	\end{figure}

	Next, we examine the ability of the proposed method to identify distributional changes in non-Gaussian time series. Specifically, $\bm x_t\in\mathbb R^2$ are generated according to 
	\begin{equation}\label{eq:nonGaussian}
	\begin{cases} 
		\bm x_t \sim \mathcal{N}(0, \bm I), & t \in \mathcal{T}_1, \\
		\bm x_t = (y_t, w_t z_t)^\top, & t \in \mathcal{T}_2, \\
		\bm x_t = (y_t, w_t z_t + y_t)^\top, & t \in \mathcal{T}_3,
	\end{cases}
	\end{equation}
	where \(y_t, w_t, z_t\) are independent and identically distributed as \(\mathcal{N}(0,1)\), and \(\mathcal{T}_1\),\(\mathcal{T}_2\), and \(\mathcal{T}_3\) denote three temporal regimes associated with distinct underlying distributions. The synthetic time series consists of 5000 observations and contains three two-dimensional regimes, as illustrated in \cref{fig:toy_data}. Notably, the distributions corresponding to  $\mathcal{T}_1$ and $\mathcal{T}_2$ share the same mean and covariance matrix (see \cref{fig:toy_data} (a) and (b)), making them indistinguishable for methods that rely on the first- or second-order statistics. 
	
	\begin{figure}[t]
		\centering
		\refstepcounter{figure}
		\includegraphics[width=15.0cm]{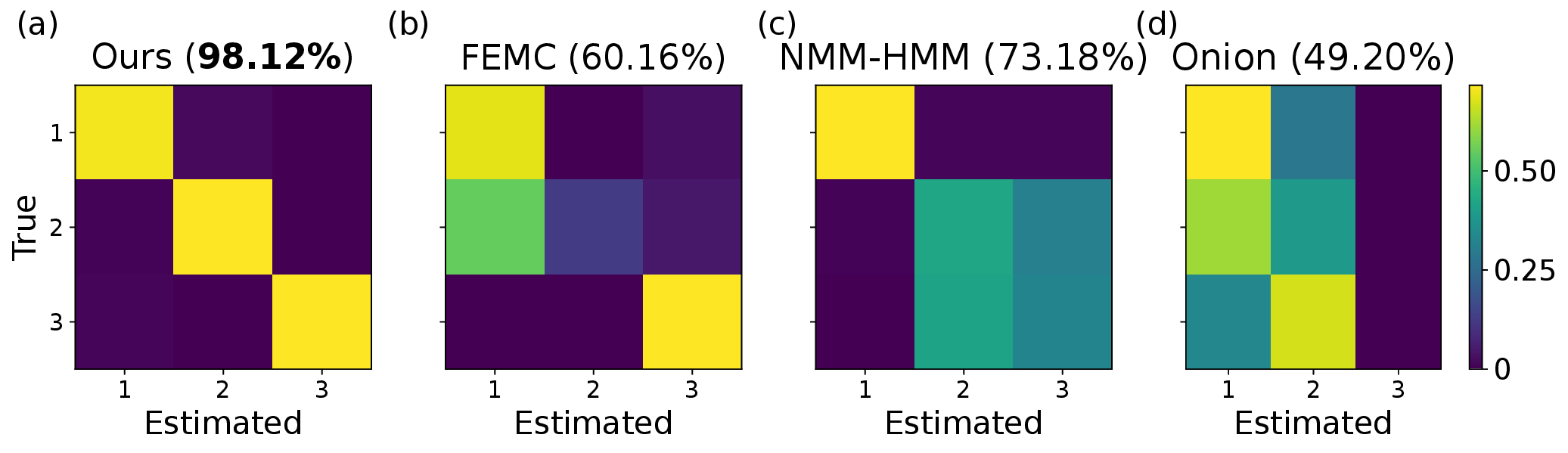}
        
        \vspace{0.45cm}
        
		\parbox[c]{15.0cm}{\footnotesize{\bf Fig.~\thefigure.} (a-d) Normalized confusion matrices of segmentation results for the example of non-Gaussian time series, obtained by the proposed method, FEMC, NMM-HMM, and Onion clustering methods. Each subtitle presents the accuracy value associated with each method, where best results are highlighted in bold font.}
		\label{fig:toy_confusion}
	\end{figure}
	
	\begin{figure}[!h]
		\centering
		\refstepcounter{figure}
		\includegraphics[scale=0.825]{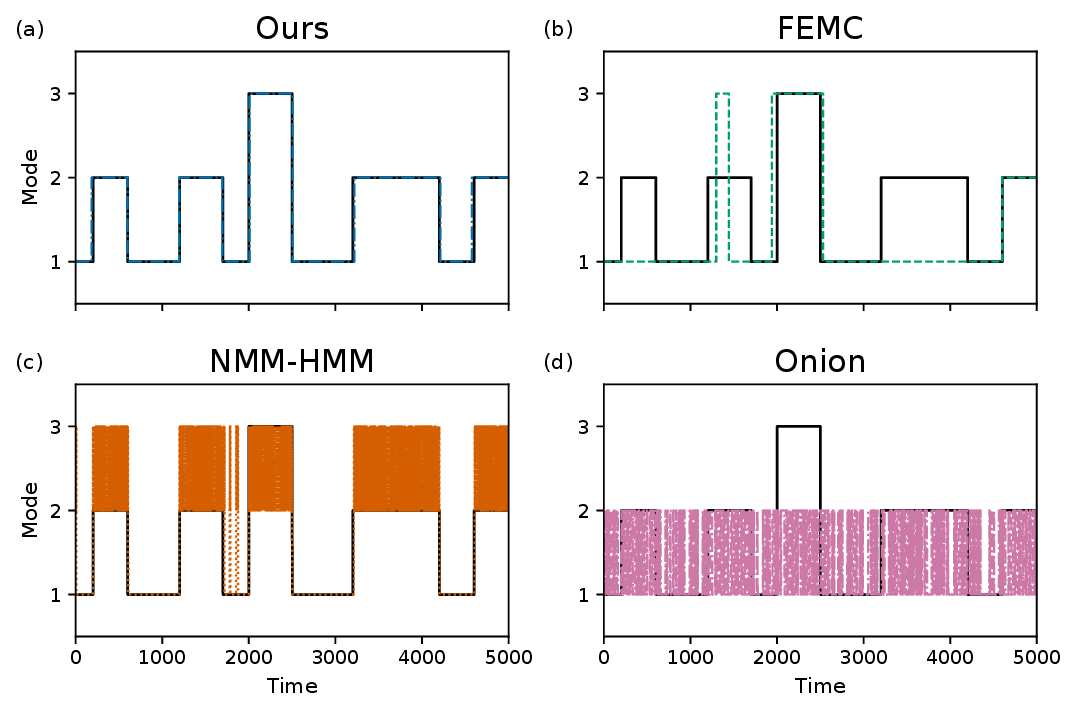}
		\parbox[c]{15.0cm}{\footnotesize{\bf Fig.~\thefigure.} (a-d) Segmentation results obtained using the proposed method, FEMC, NMM-HMM, and Onion clustering methods, where the black line indicates the ground-truth regime labels.}
		\label{fig:toy_segment}
	\end{figure}
	
	As shown in \cref{fig:toy_confusion}, the proposed FM-based method achieves the most accurate identification of the three regimes. Its normalized confusion matrix is strongly concentrated along the diagonal, indicating close agreement between the estimated and true regime labels. In contrast, both the FEMC and NMM-HMM methods exhibit significant confusion between different regimes, failing to distinguish all distributional changes. Onion Clustering performs poorly in this non-Gaussian setting. This is because histogram-based clustering procedure is less effective for distributions with complex non-Gaussian structures.
	
		To further visualize the segmentation results over time, \cref{fig:toy_segment} presents the temporal evolution of the estimated regime labels. The FM-based segmentation is closely aligned with the ground-truth regime sequence and preserves temporal consistency across successive segments. By comparison, FEMC distinguishes different regimes based on their dominant subspaces, while Onion Clustering models each regime using Gaussian distributions. As shown in \cref{fig:toy_segment} (b,d), neither method can correctly distinguish $\mathcal T_1$ from $\mathcal T_2$, and Onion Clustering identified only two regimes. Although the NMM-HMM method theoretically allows flexible distribution modeling through normalizing flow-based observation models, it produces excessive hidden-state switching between the second and third regimes during estimation, leading to incorrect segmentation results (see \cref{fig:toy_segment} (c)). The superior performance of the proposed method can be attributed to its use of regime-specific velocity fields, which capture the full distributional characteristics of each regime, rather than relying on Gaussian parametric assumptions or manually prescribed low-order statistical summaries. Consequently, the proposed method can distinguish regimes that share similar low-order moments but differ in higher-order or non-Gaussian distributional properties.

	\subsection{~Alanine dipeptide}\label{sec:ex3}
\begin{figure}[!h]
		\centering
		\refstepcounter{figure}
		\begin{minipage}[t]{0.5\textwidth}
			\centering
			\includegraphics[width=\linewidth]{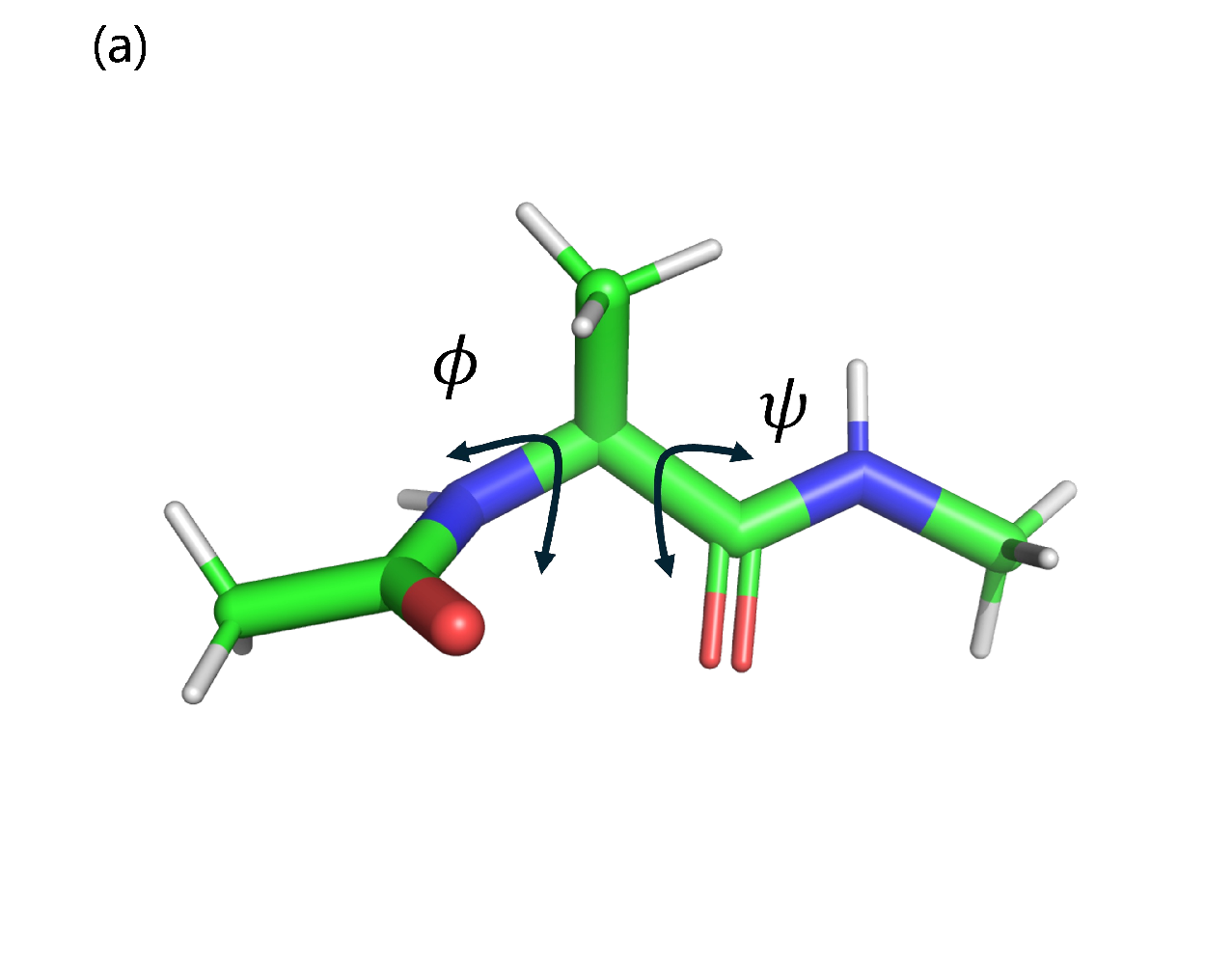}\\[-2pt]
		\end{minipage}
		\begin{minipage}[t]{0.41\textwidth}
			\centering
			\includegraphics[width=\linewidth]{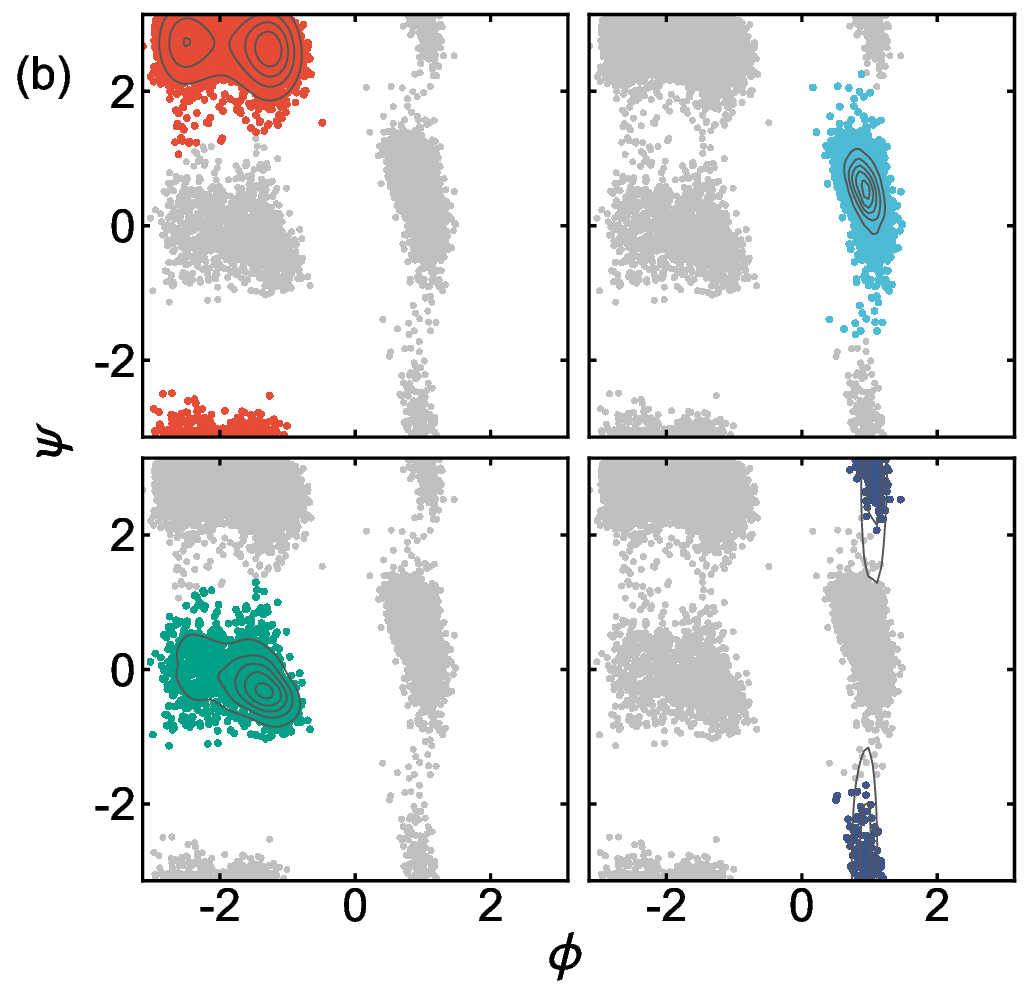}\\[-2pt]
		\end{minipage}
		
		\parbox[c]{15.0cm}{\footnotesize{\bf Fig.~\thefigure.}
			(a) Alanine dipeptide structure. (b) Four metastable states displayed by the backbone dihedral angles, where different colors indicate distinct regimes given by PCCA+.}
		\label{fig:alanine_both}
	\end{figure}

		Finally, we experiment with molecular dynamics (MD) simulation data of alanine dipeptide (Ac-A-NHMe) in explicit aqueous solution. Alanine dipeptide is a standard molecular system whose metastable conformations are commonly represented by the backbone dihedral angles $\phi$ and $\psi$ \cite{nuske2017markov}. The system has four metastable states, which can be visualized in the $\phi$-$\psi$ plane, as shown in \cref{fig:alanine_both}. Here, we investigate whether metastable states of the molecule can be identified from the processed positional trajectory representation of the $10$ heavy atoms.
	
	\begin{figure}[!t]
		\centering
		\refstepcounter{figure}
		\includegraphics[width=15.0cm]{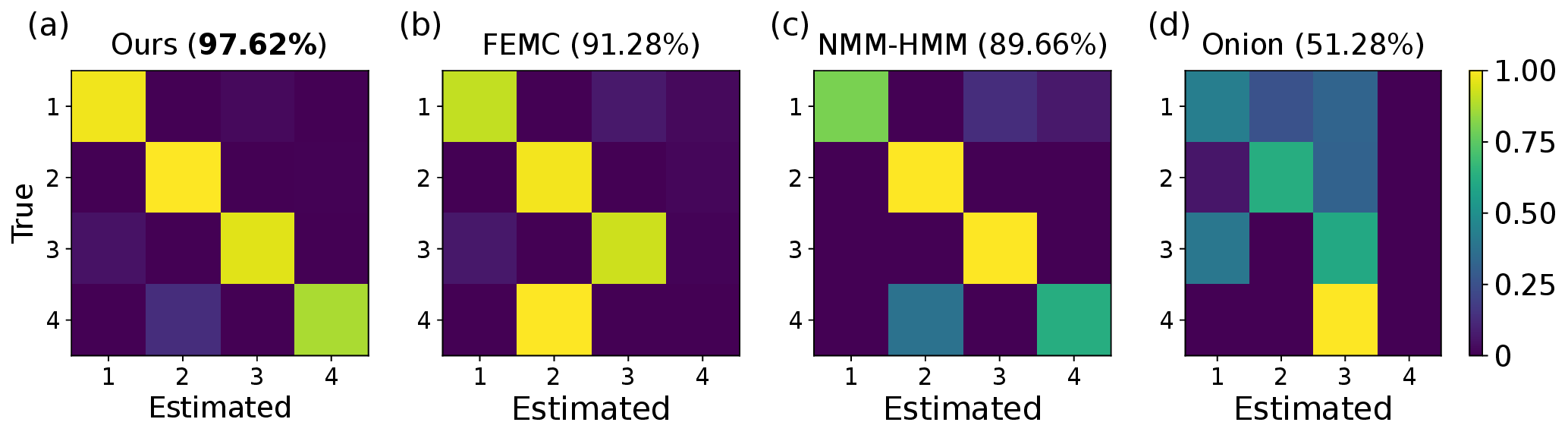}
        
        \vspace{0.45cm}
        
		\parbox[c]{15.0cm}{\footnotesize{\bf Fig.~\thefigure.} (a-d) Normalized confusion matrices of segmentation results for alanine dipeptide data, obtained by the proposed method, FEMC, NMM-HMM, and Onion clustering methods. Each subtitle presents the accuracy value associated with each method, where best results are highlighted in bold font.}
		\label{fig:alanine_segment}
	\end{figure}
	
	\begin{figure}[ht]
		\centering
		\refstepcounter{figure}
		\includegraphics[width=0.5\textwidth]{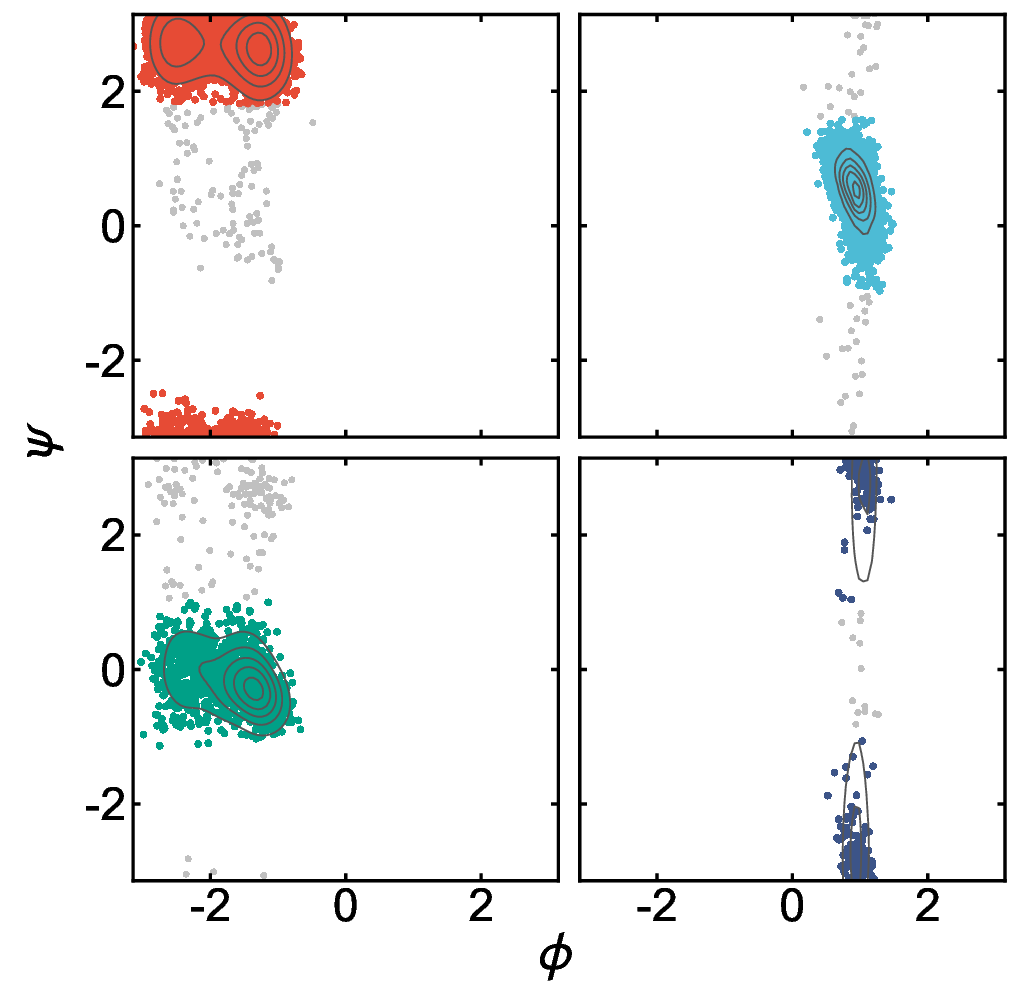}
		\parbox[c]{15.0cm}{\footnotesize{\bf Fig.~\thefigure.} Contour plots of the segmented alanine dipeptide trajectory in the $\phi$-$\psi$ dihedral-angle space. Each panel shows the samples and estimated density contours associated with one regime identified by our method.}
		\label{fig:alanine_contour}
	\end{figure}

    To generate the trajectory data used for segmentation, we employ MD trajectories provided by the \texttt{mdshare} package \cite{mdshare}. Specifically, we select a $10$ ns trajectory containing $10,000$ frames and represent each frame using the positional coordinates of the $10$ heavy atoms, yielding a $30$-dimensional time series. The coordinates are aligned by minimizing the
root-mean-square deviation between corresponding heavy atoms
in each frame and a reference structure~\cite{wehmeyer2018time}.
We apply time-lagged independent component analysis
(TICA)~\cite{molgedey1994separation,noe2015kinetic} using
\texttt{deeptime.decomposition.TICA} with kinetic-map
scaling~\cite{hoffmann2022deeptime}, which weights the components
according to their kinetic importance.
We set the TICA lag to 10 saved frames
(\(10\,\mathrm{ps}\)), following the lag used by Cao et
al.~\cite{cao2025amuset} for alanine dipeptide with pairwise
heavy-atom distances as input. With the default eigenvalue cutoff
\(\epsilon=10^{-6}\) in \texttt{deeptime}, the coordinate covariance
matrix has an effective rank of 24. We therefore retain all 24
available TICA components. All segmentation methods compared in
this example use the same 24-dimensional representation obtained
from a single fitted TICA transform.
This procedure extracts features from the heavy-atom coordinates
without requiring manually prescribed reaction coordinates or
low-dimensional summary statistics for segmentation.
	
	\cref{fig:alanine_segment} presents segmentation results obtained using the proposed FM-based method, FEMC, NMM-HMM, and Onion clustering, where all comparison methods share identical input data with time intervals uniformly rescaled to $[0,1]$. The normalized confusion matrix produced by the FM-based method exhibits the strongest diagonal dominance and achieves the highest segmentation accuracy, indicating close agreement with the four metastable regimes. Although FEMC achieves relatively good performance, it does not fully recover the four-state structure, as the fourth regime is frequently misclassified as regime 2. NMM-HMM provides a more balanced identification of the four regimes, but still exhibits noticeable inter-regime confusion, particularly between regimes 1 and 4. Onion clustering performs substantially worse and shows substantial off-diagonal errors across several regimes, suggesting that the histogram-based clustering method is less suitable for this high-dimensional molecular dynamics trajectory.
	
	\cref{fig:alanine_contour} shows the distributions of the molecular conformations associated with the identified regimes in the $\phi$-$\psi$ space. The extracted regimes from the atomic coordinate trajectories align well with the underlying metastable states. This strong performance can be attributed to the ability of the FM-based framework to effectively characterize high-dimensional complex distributions, together with the effectiveness of the temporal regularization.
    
    \begin{center}
    \refstepcounter{table}
    \label{tab:dynamics_stats}
		{\footnotesize{\bf Table 1.} Comparison of metastable-state identification and transition-event
detection for alanine dipeptide. Each metric is computed separately for each run and
reported as mean \(\pm\) standard deviation over five independent
runs.\\
			\vspace{2mm}
			\begin{tabular}{ccccc}
				\hline
				{Metric}      & {Ours}      & {FEMC}       & {NMM-HMM}            & {Onion} \\\hline
				{F1 score}           & {\textbf{0.72 ± 0.07}}       & {0.27 ± 0.15}    & {0.17 ± 0.24}      & {0.04 ± 0.01}\\
				{Within-run mean of PCCA+ membership consistency }  & {\textbf{0.94 ± 0.01}}   & {0.88 ± 0.02}    & {0.79 ± 0.14}     & {0.43 ± 0.04} \\
				{Within-run variance of PCCA+ membership consistency }    & {\textbf{0.03 ± 0.01}}   & {0.07 ± 0.01}    & {0.12 ± 0.07}     & {0.22 ± 0.01} \\
				\hline
		\end{tabular}}
	\end{center}

Table~\ref{tab:dynamics_stats} summarizes the
state-identification and transition-event detection metrics for
alanine dipeptide over five independent runs. The proposed method
achieves the highest mean PCCA+ membership consistency and the
lowest within-run variance of this measure, averaged over the five
runs. These results indicate closer agreement with the PCCA+
reference assignments and smaller frame-to-frame variation in
that agreement. The proposed method also achieves the highest mean
F1 score, indicating closer agreement with the reference transition
events. FEMC and NMM-HMM achieve relatively high mean membership
consistency, but their mean F1 scores are substantially lower.
Onion clustering has the lowest mean membership consistency and
mean F1 score among the methods compared.
        
	\section{Conclusion}
	\label{sec:Conclusion}
		In this paper, we develop a novel flow matching–based framework for modeling and segmenting non-stationary and non-Gaussian time series. Compared with existing segmentation approaches, the proposed framework effectively identifies hidden dynamical regimes and distributional transitions, while flexibly representing complex non-Gaussian distributions without relying on predefined distribution families or manually prescribed low-dimensional summary statistics. Numerical experiments demonstrate its advantage in segmentation accuracy, as well as its applicability to high-dimensional stochastic dynamical systems. While  the agreement with PCCA+ reference states and transition events supports the physical relevance of the identified regimes, the quantitative recovery of kinetic properties, such as residence-time distributions and transition rates, has not been evaluated in the present work. Future work will focus on extending the framework to online and real-time segmentation, as well as developing a unified framework for the simultaneous optimization of segmentation and dynamical modeling to quantitatively characterize the kinetic properties of the underlying system.

	\appendix
	
	\appendix
	\section*{Appendix A: Analysis of the FM loss}
	\refstepcounter{section}
	\label{app:FM-loss}
	\addcontentsline{toc}{section}{Appendix A: Analysis of the FM loss}
	
	In the finite-data setting, $\mathcal{L}_{\mathrm{FM}}$ can be calculated as
	\begin{align}
		\mathcal{L}_{\mathrm{FM}} 
		&= \frac{1}{N} \sum_{n=1}^{N} 
		\mathbb{E}\!\left[
		\sum_{k=1}^{K} \gamma^{k}(t_{n})
		\left\Vert 
		u_{\theta}^{k}(\bm x_{t_{n}}^{s}, s) - (\bm x_{t_{n}} - \bm x_{t_{n}}^{0})
		\right\Vert^{2}
		\right] \nonumber \\
		&= \frac{1}{N} \sum_{n=1}^{N} \sum_{k=1}^{K} \gamma^{k}(t_{n})
		\mathbb{E}\!\left[
		\left\Vert 
		u_{\theta}^{k}(\bm x_{t_{n}}^{s}, s) - (\bm x_{t_{n}} - \bm x_{t_{n}}^{0})
		\right\Vert^{2}
		\right] \nonumber \\
		&\ge \frac{1}{N} \sum_{n=1}^{N} 
		\min_{k} 
		\mathbb{E}\!\left[
		\left\Vert 
		u_{\theta}^{k}(\bm x_{t_{n}}^{s}, s) - (\bm x_{t_{n}} - \bm x_{t_{n}}^{0})
		\right\Vert^{2}
		\right].
	\end{align}
	The inequality becomes an equality if
	\begin{equation}
		\gamma^{k}(t_n) =
		\begin{cases}
			1, & k = \arg\min_{l} 
			\mathbb{E}\!\left[
			\left\Vert 
			u_{\theta}^{l}(\bm x_{t_{n}}^{s}, s) - (\bm x_{t_{n}} - \bm x_{t_{n}}^{0})
			\right\Vert^{2}
			\right], \\
			0, & \text{otherwise}.
		\end{cases}
	\end{equation}
    Thus, with no regularization terms in the objective function and no restriction on the function class of $\Gamma_\theta$, there exists an optimal $\Gamma_\theta$ such that $\Gamma_\theta(t_n)$ is a one-hot vector for every observed time point $t_n$ in the dataset.
	
	Notice that a similar analysis for the optimal segmentation function has also been considered 
	in \cite{gerber2017toward}. We include it here for completeness.
	
	\section*{Appendix B: Analysis of the smoothing loss}
	\refstepcounter{section}
	\label{app:smoothing-loss}
	\addcontentsline{toc}{section}{Appendix B: Analysis of the smoothing loss}
	
	For any $n \in [1,N-1]$, by the Cauchy--Schwarz inequality, we have
	\begin{align}
		\int_{t_n}^{t_{n+1}} 
		\left\Vert \frac{\partial \bm \Gamma_{\theta}(t)}{\partial t} \right\Vert^2 \mathrm{d}t
		&\ge 
		2 \int_{t_n}^{t_{n+1}} 
		\left( \frac{\partial \tilde{\bm \Gamma}_{\theta}(t)}{\partial t} \right)^{\!\top}
		\frac{\partial \bm \Gamma_{\theta}(t)}{\partial t} \, \mathrm{d}t
		- \int_{t_n}^{t_{n+1}} 
		\left\Vert \frac{\partial \tilde{\bm \Gamma}_{\theta}(t)}{\partial t} \right\Vert^2 \mathrm{d}t \nonumber \\
		&=
		2 \left( 
		\frac{\bm \Gamma_{\theta}(t_{n+1}) - \bm \Gamma_{\theta}(t_n)}{t_{n+1} - t_n}
		\right)^{\!\top}
		\left( \bm \Gamma_{\theta}(t_{n+1}) - \bm \Gamma_{\theta}(t_n) \right) \nonumber \\
		&\quad
		- \left\Vert 
		\frac{\bm \Gamma_{\theta}(t_{n+1}) - \bm \Gamma_{\theta}(t_n)}{t_{n+1} - t_n}
		\right\Vert^2 (t_{n+1} - t_n) \nonumber \\
		&=
		\frac{\left\Vert \bm \Gamma_{\theta}(t_{n+1}) - \bm \Gamma_{\theta}(t_n) \right\Vert^2}
		{t_{n+1} - t_n} \nonumber \\
		&=
		\int_{t_n}^{t_{n+1}} 
		\left\Vert \frac{\partial \tilde{\bm \Gamma}_{\theta}(t)}{\partial t} \right\Vert^2 \mathrm{d}t.
	\end{align}
	Summing over all intervals, we obtain
	\begin{align}
		\mathcal{L}_{\mathrm{S}}
		&= \frac{1}{T} \int_0^T 
		\left\Vert \frac{\partial \bm \Gamma_{\theta}(t)}{\partial t} \right\Vert^2 \mathrm{d}t \nonumber \\
		&\ge \frac{1}{T} \sum_{n=0}^{N} 
		\int_{t_n}^{t_{n+1}} 
		\left\Vert \frac{\partial \bm \Gamma_{\theta}(t)}{\partial t} \right\Vert^2 \mathrm{d}t \nonumber \\
		&\ge 
		\frac{1}{T} \sum_{n=0}^{N} 
		\int_{t_n}^{t_{n+1}} 
		\left\Vert \frac{\partial \tilde{\bm \Gamma}_{\theta}(t)}{\partial t} \right\Vert^2 \mathrm{d}t \nonumber \\
		&= \tilde{\mathcal{L}}_{\mathrm{S}}.
	\end{align}
	
	\section*{Appendix C: Model architectures}
	\refstepcounter{section}
	\label{app:model-details}
	\addcontentsline{toc}{section}{Appendix C: Model architectures}
	For the proposed FM-based method, each regime-specific velocity field $u_\theta^k(\bm x,s)$ is represented by a separate MLP with its own parameters. Each velocity network contains 4 fully connected layers with 32 hidden units per layer, and the membership network contains 4 fully connected layers with 128 hidden units per layer. ReLU activation functions are used in all networks, and a softmax output layer is used for the membership network to enforce the probability simplex constraint. To improve the representation of time-dependent memberships, the scalar time input is first mapped by a Fourier feature embedding with 128 frequency components and frequency scale 100. The models are trained using the Adam optimizer with a learning rate \(1\times 10^{-3}\), batch size 1024, and 2000 training epochs.
	
	For the FEMC method, we follow the finite element clustering framework of \cite{horenko2010finite}. This method minimizes a regularized averaged clustering functional over the regime-specific parameters and the time-dependent affiliation functions. The affiliation functions are constrained to the probability simplex, and their temporal variation is penalized by a Tikhonov-type regularization term, which promotes persistent regime assignments. In our experiments, we use the geometric clustering and EOF-type model distance functionals defined in Eqs.~(6) and (9) of \cite{horenko2010finite}, respectively. The former measures the squared Euclidean distance to regime centers and is used in the example of \Cref{sec:ex1}~~~, while the latter measures the reconstruction error from a regime-specific low-dimensional subspace and is adopted in the remaining numerical examples. For each numerical example, we run FEMC with both distance functionals and report the result with the better segmentation accuracy. The time domain is discretized using 100 finite element intervals, and the regularization parameter is set to \(\epsilon=1\times 10^{-3}\).
	
	For NMM-HMM, we use the normalizing flow mixture model based HMM proposed in \cite{ghosh2020robust}. The hidden process is modeled by an HMM with \(K\) hidden states, where \(K\) is chosen consistently with the number of regimes used in each numerical example. Each state-dependent emission distribution is modeled as a mixture of five RealNVP components \cite{dinh2017density}. The initial probabilities of HMM, transition matrix, mixture weights, and flow parameters are estimated by an Expectation-Maximization (EM) procedure. We use 100 EM iterations, and within each EM iteration the flow parameters are updated for 20 gradient steps with learning rate \(1\times 10^{-3}\).
	
	For Onion clustering, we follow the layer-by-layer unsupervised procedure of \cite{becchi2024layer}, which iteratively identifies the dominant state with the highest-density peak from the data histogram and then repeats the analysis after removing the assigned samples. The method does not require a prescribed number of regimes. In our experiments, we set the time-resolution parameter as \(\Delta t=5\) and use 50 histogram bins.
	
	\section*{Appendix D: Choice of $K$ via cross-validation}
	\refstepcounter{section}
	\label{app:training-details}
	\addcontentsline{toc}{section}{Appendix D: Choice of $K$ via cross-validation}
	\begin{figure}[!t]
		\centering
		\refstepcounter{figure}
		\includegraphics[width=0.6\textwidth]{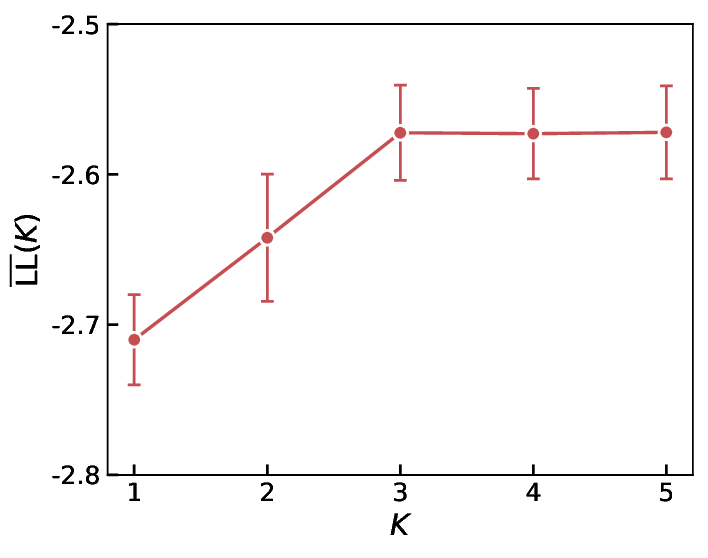}
		\label{fig:toy_likelihood}
		\parbox[c]{15.0cm}{\footnotesize{\bf Fig.~\thefigure.} Cross-validation log-likelihood for determining the optimal $K$.
Error bars represent the standard deviation over $20$
experiments, with network parameters independently initialized
in each experiment.}
		\label{fig:toy_validation}
	\end{figure}

We select the number of regimes $K$ using $L$-fold cross-validation. Since FM is a method for training
continuous normalizing flows, log-likelihood is commonly used
to evaluate how well FM models fit the target distribution
\cite{lipman2023flow}. Moreover, recent theoretical results
show that, under suitable regularity conditions, the
velocity-field approximation error in FM can control the
KL divergence between the target and generated distributions
\cite{su2025flow}. These results motivate our use of the
mean validation log-likelihood for selecting $K$.

Specifically, we randomly shuffle the observation indices
and partition the dataset $\mathcal D$ into $L=5$ folds of
approximately equal size, denoted by
$\mathcal D_1,\ldots,\mathcal D_L$, while retaining the
original time stamp associated with each observation.
For each candidate $K$, the model is trained on $L-1$
folds and evaluated on the remaining fold.

During validation, the parameters of both the assignment
network $\bm\Gamma_\theta$ and the component velocity-field
networks $\bm U_\theta$ are kept fixed.
For each validation observation \((t,\bm x_t)\), we normalize its
original timestamp \(t\) using \(t_{\min}\) and \(t_{\max}\) from
the first and last training frames of the corresponding fold.
We then evaluate the trained assignment network at the normalized
timestamp to obtain the soft assignment weights. The resulting soft assignment weights are used to
construct the conditional velocity field defined in
\Cref{sec:Modeling}~~, which induces the conditional density
\(p_\theta(\bm x_t\mid t)\).
The log-density is computed using the continuous
normalizing flow change-of-variables formula,
by solving the flow ODE backward and integrating
the divergence of the combined velocity field,
as described in Appendix~C of \cite{lipman2023flow}.
No model parameters are updated using validation data.

For a given $K$, the mean validation log-likelihood on
$\mathcal D_l$ is defined as

\begin{equation}
    \label{eq:cv-loglikelihood}
    \mathrm{LL}_l(K)
    =
    \frac{1}{|\mathcal D_l|}
    \sum_{(t,\bm x_t)\in\mathcal D_l}
    \log p_{t,K}^{(-l)}(\bm x_t),
\end{equation}

where $p_{t,K}^{(-l)}$ denotes the conditional density
induced by the model trained on
$\mathcal D\setminus\mathcal D_l$ with $K$ regimes.
The normalization by $|\mathcal D_l|$ gives the
average log-likelihood per validation observation.
We then average the scores over all folds to obtain
$\overline{\mathrm{LL}}(K)
=L^{-1}\sum_{l=1}^{L}\mathrm{LL}_l(K)$.
The number of regimes is selected at the elbow of
the resulting curve, beyond which increasing $K$
provides little improvement.
The procedure is summarized in
Algorithm~\ref{alg:cv-K}.

    \begin{algorithm}[htbp]
    \caption{Selection of $K$ via cross-validation}
    \label{alg:cv-K}
    \begin{algorithmic}[1]
    \REQUIRE Dataset $\mathcal D$, candidate regime numbers $\mathcal K$,
    and number of folds $L$
    \STATE Randomly partition the observation indices into $L$ folds,
    retaining the original time stamps.
    \FOR{each $K\in\mathcal K$}
        \FOR{$l=1,\ldots,L$}
            \STATE Initialize and train a model with $K$ regimes on
            $\mathcal D\setminus\mathcal D_l$.
            \STATE Apply the training-time transformation to the validation
timestamps and evaluate the trained assignment network at the
resulting time inputs.
            \STATE Compute $\mathrm{LL}_l(K)$
            using~\eqref{eq:cv-loglikelihood}.
        \ENDFOR
        \STATE Compute
        $\overline{\mathrm{LL}}(K)
        =L^{-1}\sum_{l=1}^{L}\mathrm{LL}_l(K)$.
    \ENDFOR
    \STATE Select $K$ at the elbow of the
    $\overline{\mathrm{LL}}(K)$ curve.
    \RETURN Selected number of regimes $K$
    \end{algorithmic}
    \end{algorithm}
    
    As shown in \cref{fig:toy_validation}, we apply five-fold
    cross-validation to the numerical example in \Cref{sec:ex2}.~~
    The mean validation log-likelihood increases up to $K=3$ and
    shows little further improvement for larger $K$.
    Accordingly, we select $K=3$ for this example. The same cross-validation procedure is used to select $K$ for the other numerical examples.

    \section*{Appendix E: Details of evaluation metrics}
	\refstepcounter{section}
	\label{app:Pecision-Recall}
	\addcontentsline{toc}{section}{Appendix E: Precision and Recall of Langevin dynamical systems}

For examples where the true segmentation is unavailable, we use
\texttt{deeptime} \cite{hoffmann2022deeptime} to construct reference MSMs and perform PCCA+ analysis.
We discretize the input feature space using RegularSpace clustering,
where \(d_{\min}\) specifies the minimum distance between cluster centers, and the resulting discrete trajectories are used to estimate the MSMs.
The number of microstates follows from the clustering
obtained at the chosen \(d_{\min}\). For the two- and three-dimensional
Langevin systems, we construct the reference MSMs from the original
coordinates of the noise-free trajectories and perform segmentation
using the corresponding noisy coordinates. For alanine dipeptide, we
use the periodic representation
\((\cos\phi,\sin\phi,\cos\psi,\sin\psi)\) of the backbone dihedral
angles for the reference MSM~\cite{wang2019past}. For segmentation,
we use the 24 TICA features extracted from the Cartesian coordinates
of the ten heavy atoms, as described in \cref{sec:ex3}.~~
Table~\ref{tab:msm-evaluation-parameters} summarizes the settings.

\begin{center}
    \refstepcounter{table}
    \label{tab:msm-evaluation-parameters}
    {\footnotesize{\bf Table 2.}
    Input features, reference MSM parameters,
    and transition-event evaluation settings. Lags and matching
    tolerances are given in saved frames. The values in parentheses
    give the corresponding physical times for alanine dipeptide.\\
    \vspace{2mm}
    \begin{tabular}{ccccccc}
        \hline
        System & Reference MSM features & \(d_{\min}\) & MSM lag &
        Segmentation features & \(\theta_{\mathrm{core}}\) &
        Matching tolerance \\
        \hline
        2D Langevin &
    \shortstack[l]{Noise-free\\coordinates} &
    0.02 & 8 &
    \shortstack[l]{Noisy\\coordinates} &
    0.95 & 30 \\
    3D Langevin &
    \shortstack[l]{Noise-free\\coordinates} &
    0.06 & 8 &
    \shortstack[l]{Noisy\\coordinates} &
    0.95 & 30 \\
    Alanine dipeptide &
    \shortstack[l]{\((\cos\phi,\sin\phi,\)\\
                   \(\cos\psi,\sin\psi)\)} &
    0.22 & \shortstack{6\\(\(6\,\mathrm{ps}\))} &
    \shortstack[l]{24 TICA features from\\heavy-atom coordinates} &
    0.95 & \shortstack{30\\(\(30\,\mathrm{ps}\))} \\
    \hline
    \end{tabular}}
\end{center}

\begin{figure}[ht]
		\centering
		\refstepcounter{figure}
		\includegraphics[width=0.85\textwidth]{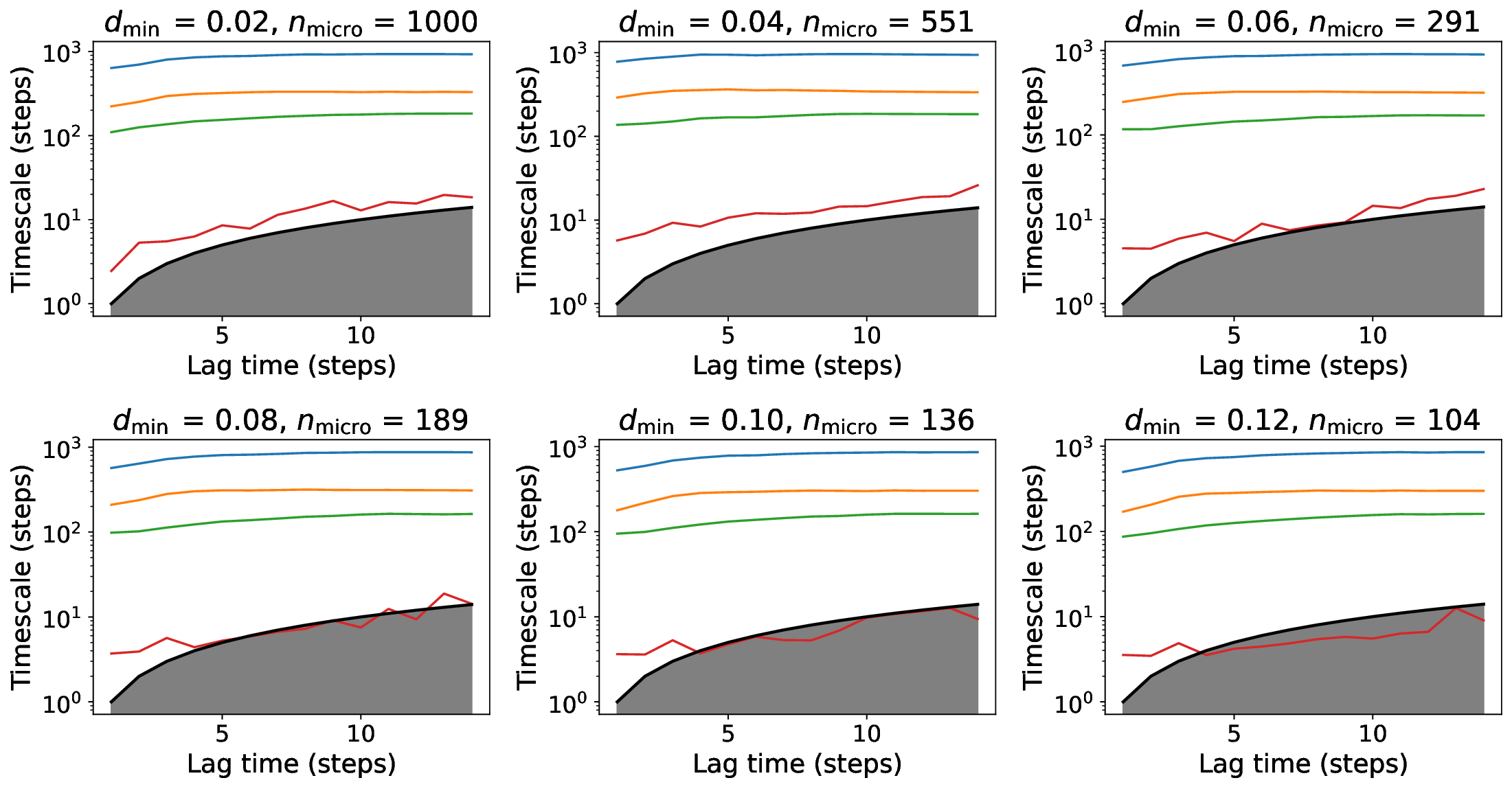}
        
        \vspace{0.45cm}
        
		\parbox[c]{15.0cm}{\footnotesize{\bf Fig.~\thefigure.} Implied timescale (steps) as a function of lag time (steps) for varying minimum distance $d_{\min}$ and number of microstates $n_\mathrm{micro}$ for two-dimensional Langevin system. }
		\label{fig:its2d}
	\end{figure}

\begin{figure}[ht]
		\centering
		\refstepcounter{figure}
		\includegraphics[width=0.85\textwidth]{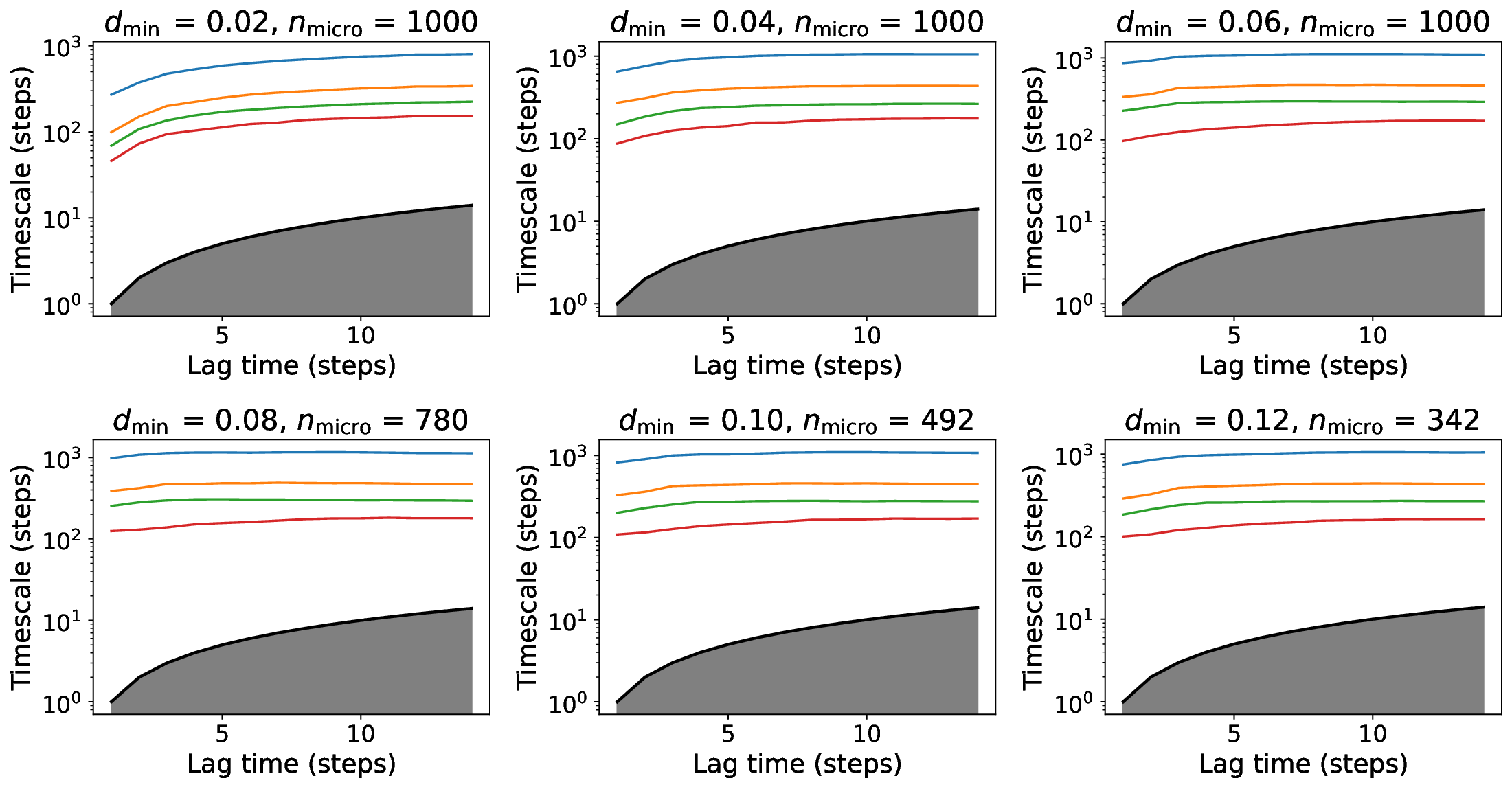}
        
        \vspace{0.45cm}
        
		\parbox[c]{15.0cm}{\footnotesize{\bf Fig.~\thefigure.} Implied timescale (steps) as a function of lag time (steps) for varying minimum distance $d_{\min}$ and number of microstates $n_\mathrm{micro}$ for three-dimensional Langevin system. }
		\label{fig:its3d}
	\end{figure}

\begin{figure}[!t]
		\centering
		\refstepcounter{figure}
		\includegraphics[width=15.0cm]{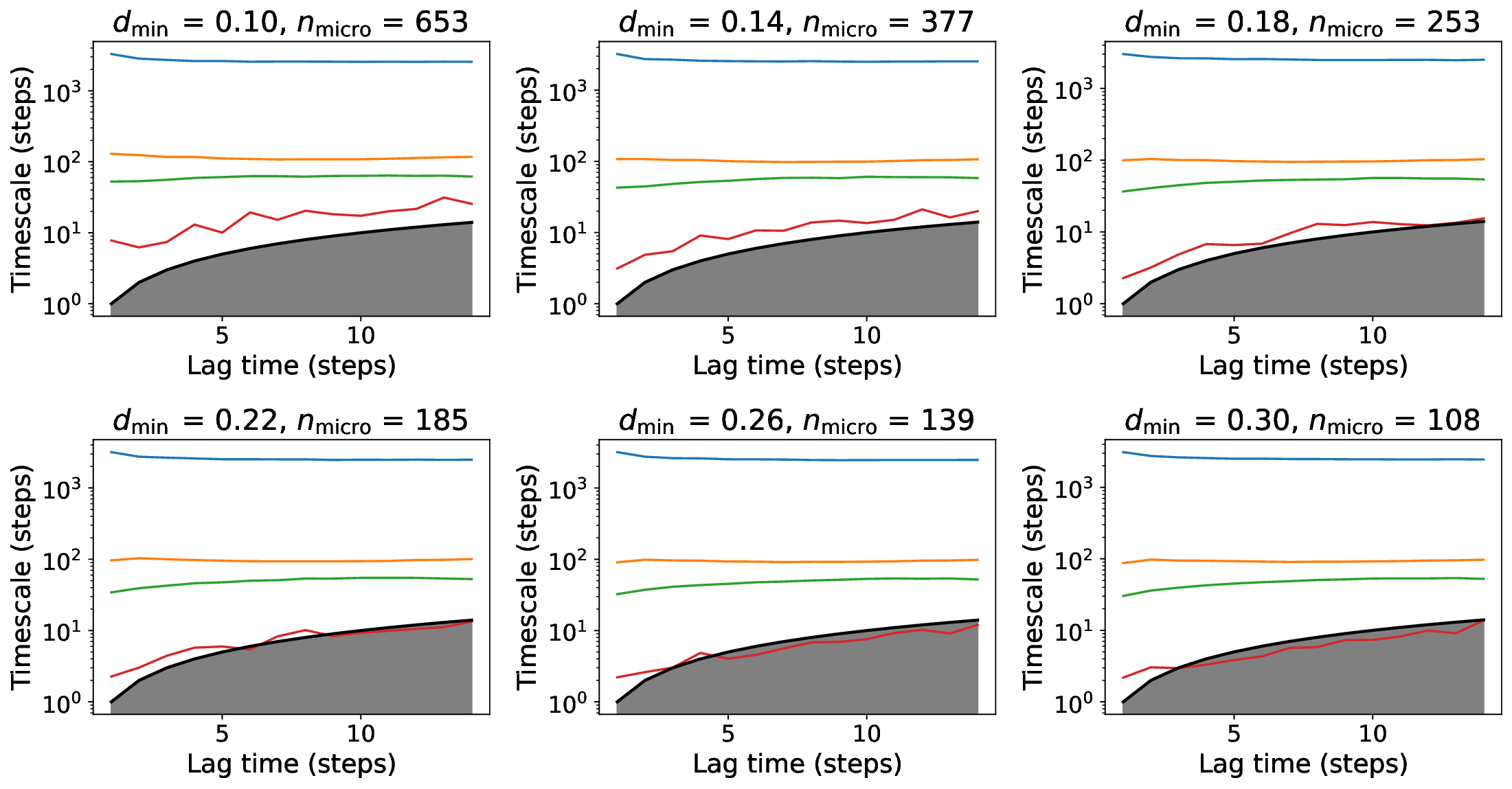}
        
        \vspace{0.45cm}
        
		\parbox[c]{15.0cm}{\footnotesize{\bf Fig.~\thefigure.} Implied timescale (steps) as a function of lag time (steps) for varying minimum distance $d_{\min}$ and number of microstates $n_\mathrm{micro}$ for alanine dipeptide. }
		\label{fig:its}
	\end{figure}

To choose the MSM lag, we estimate the implied timescales (ITSs) of the dominant relaxation processes at several
candidate lags and select a lag in the range where these timescales
begin to level off~\cite{prinz2011generation}. To choose \(d_{\min}\),
we compare the dominant ITSs at the same lag across candidate
discretizations. The variational principle for reversible dynamics
motivates favoring discretizations that yield relatively long
estimates of the dominant ITSs~\cite{NoeNuske2013VAC}. 
\Cref{fig:its2d,fig:its3d,fig:its} show these comparisons for the
two-dimensional Langevin, three-dimensional Langevin, and alanine
dipeptide systems, respectively. For alanine dipeptide, the discretization with \(d_{\min}=0.22\)
shown in \cref{fig:its} contains 185 microstates.

For each observation \(\bm x_t\), PCCA+ provides a membership vector
\(\bm m_t\in\mathbb{R}^K\), with \(m_{t,k}\geq 0\) and
\(\sum_{k=1}^K m_{t,k}=1\). We define the core set of metastable
state \(k\) as
\[
C_k
=
\left\{
\bm x_t:
k=\arg\max_i m_{t,i},
\quad m_{t,k}\geq\theta_{\mathrm{core}}
\right\},
\qquad k=1,\ldots,K.
\]
The dimensionless membership threshold is
\(\theta_{\mathrm{core}}=0.95\) in all three examples.

To define reference transition events, we adopt a core-to-core
criterion. An interval \([t,t']\) is a transition event from state
\(i\) to state \(j\) (\(i\neq j\)) if the system leaves \(C_i\) at
time \(t\) and first reaches \(C_j\) at time \(t'\), without visiting
any core set in between. This criterion avoids counting rapid
state-label fluctuations near metastable-state boundaries as
distinct transitions.

\begin{figure}[!h]
		\centering
		\refstepcounter{figure}
		\includegraphics[width=0.425\textwidth]{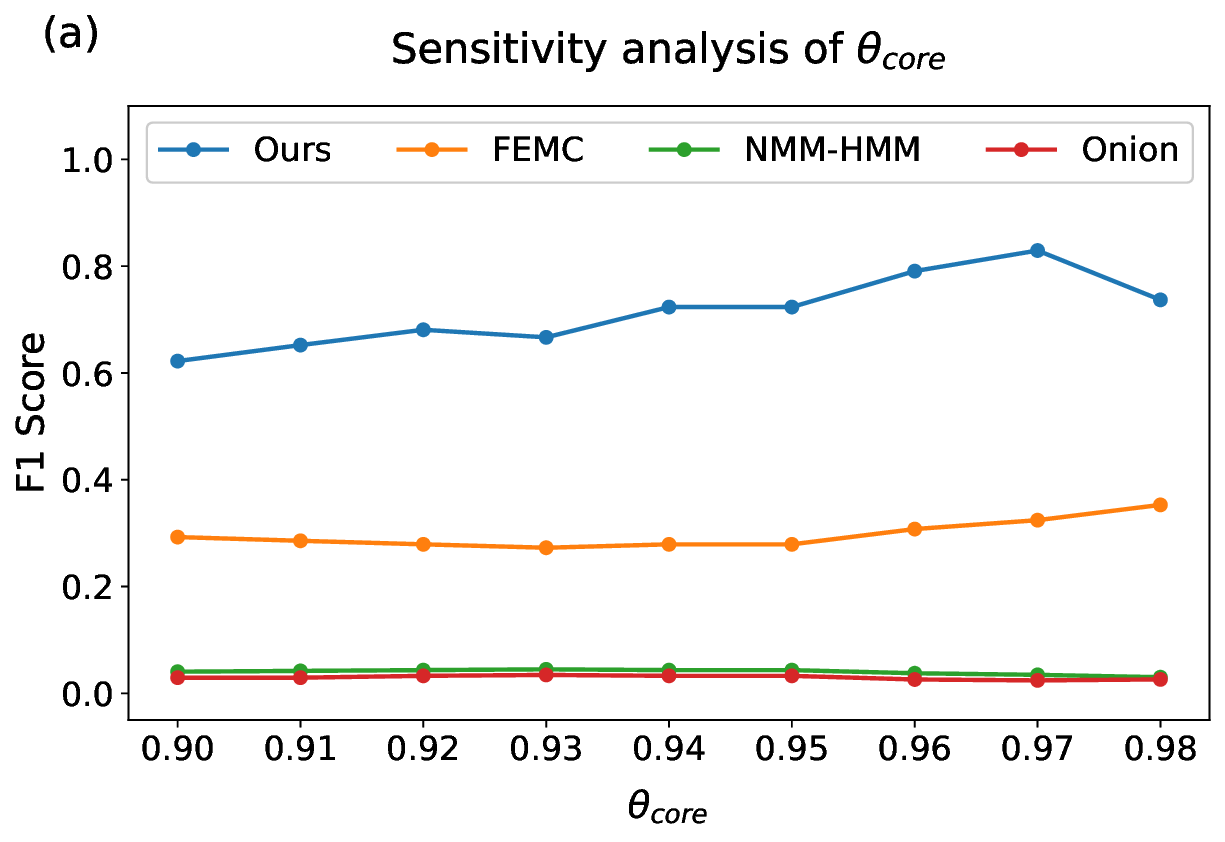}
		\includegraphics[width=0.425\textwidth]{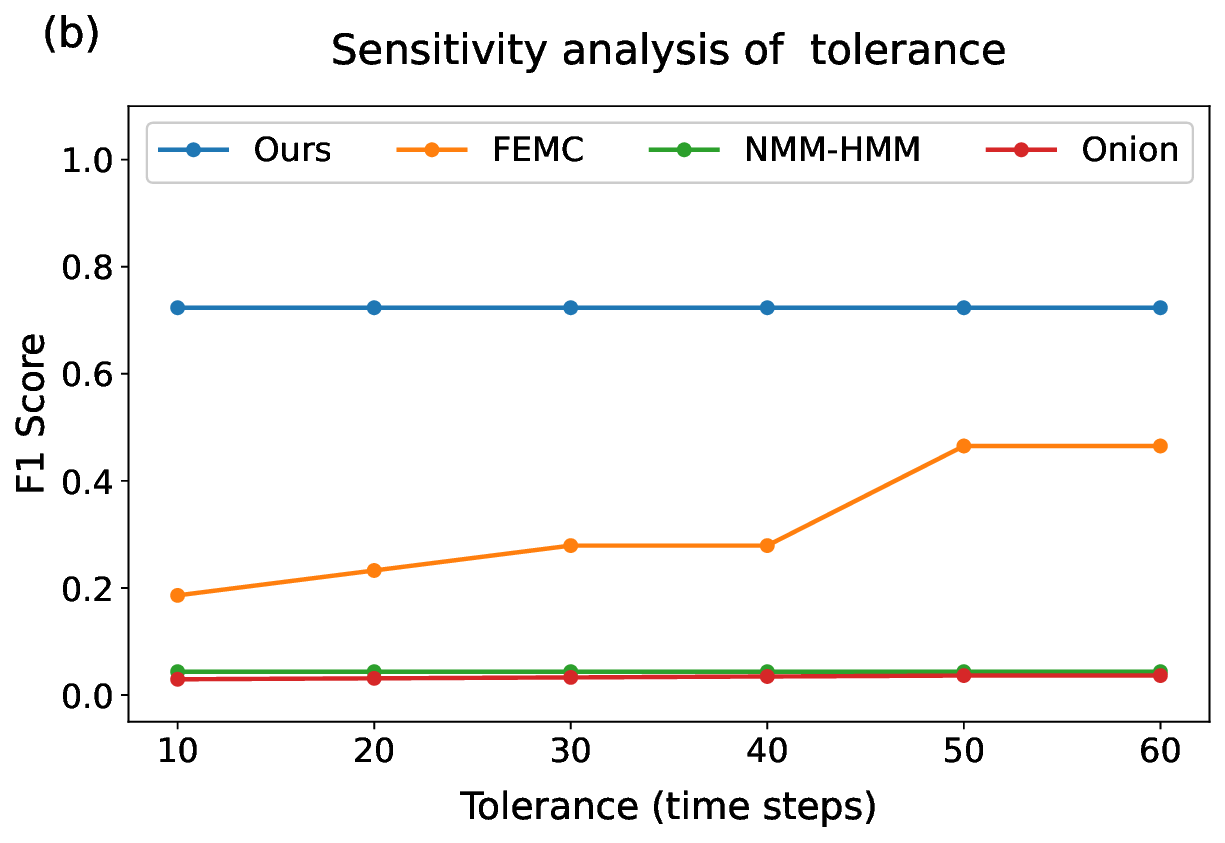} 
        
        \vspace{0.45cm}
        
		\parbox[c]{15.0cm}{\footnotesize{\bf Fig.~\thefigure.} Sensitivity analysis of the F1 score with respect to (a) $\theta_{core}$ and (b) tolerance for alanine dipeptide. The curves show the F1 scores from a single run.}
		\label{fig:sensitivity}
	\end{figure}

To match a detected transition to a reference
event, we extend the reference interval by 30 saved frames at
each end and look for a detected event with the same initial and
final states within the extended interval. For the two Langevin
systems, we report the tolerance in frames, following the time
convention of the source data~\cite{becchi2024layer}. For alanine
dipeptide, the saved frames are \(1\,\mathrm{ps}\) apart, so the
tolerance is \(30\,\mathrm{ps}\) at each end.
If multiple detected transitions match the same reference event,
only one is counted as a true positive (TP). Unmatched detected
events are counted as false positives (FP), and unmatched reference
events are counted as false negatives (FN). We compute precision,
recall, and the F1 score as
\[
\mathrm{Precision}
=
\frac{\mathrm{TP}}{\mathrm{TP}+\mathrm{FP}},
\qquad
\mathrm{Recall}
=
\frac{\mathrm{TP}}{\mathrm{TP}+\mathrm{FN}},
\qquad
\mathrm{F1}
=
\frac{2\,\mathrm{Precision}\,\mathrm{Recall}}
{\mathrm{Precision}+\mathrm{Recall}}.
\]
A higher F1 score indicates closer agreement between the detected
transition events and the PCCA+ reference events.
For alanine dipeptide, we examine how the core
threshold and matching tolerance affect the F1 score in
\cref{fig:sensitivity}. Both parameters affect the measured F1
scores, and the proposed method attains the highest F1 score at
each tested value in both sweeps.

\begin{center}
    \refstepcounter{table}
    \label{tab:dynamics_stats_component}
    {\footnotesize{\bf Table 3.}
    Comparison of metastable-state identification
    and transition-event detection. Values are reported as mean
    \(\pm\) standard deviation over five independent runs.\\
    \vspace{2mm}
    \begin{tabular}{ccccc}
        \hline
        Metric & Ours & FEMC & NMM-HMM & Onion \\
        \hline
        Precision & \(0.83 \pm 0.16\) & \(0.39 \pm 0.21\) &
                    \(0.12 \pm 0.19\) & \(0.02 \pm 0.00\) \\[5pt]
        Recall    & \(0.66 \pm 0.06\) & \(0.20 \pm 0.11\) &
                    \(0.69 \pm 0.37\) & \(0.72 \pm 0.11\) \\[5pt]
        TP        & \(18.60 \pm 3.38\) & \(6.20 \pm 3.60\) &
                    \(19.60 \pm 11.66\) & \(20.40 \pm 4.72\) \\[5pt]
        FP        & \(4.20 \pm 3.97\) & \(8.80 \pm 1.72\) &
                    \(1111.80 \pm 933.86\) & \(1108.60 \pm 4.72\) \\[5pt]
        FN        & \(9.60 \pm 2.42\) & \(22.00 \pm 1.90\) &
                    \(8.60 \pm 11.13\) & \(7.80 \pm 3.37\) \\
        \hline
    \end{tabular}}
\end{center}

Table~\ref{tab:dynamics_stats_component} reports
precision, recall, and the numbers of TP, FP, and FN events for
alanine dipeptide. We compute each metric separately for each run
and report its mean and standard deviation across five independent
runs. The proposed method achieves the highest mean precision.
FEMC has the lowest mean recall, while NMM-HMM and Onion produce
more than 1,100 false positives per run on average.

\begin{figure}[!h]
		\centering
		\refstepcounter{figure}
		\includegraphics[width=0.425\textwidth]{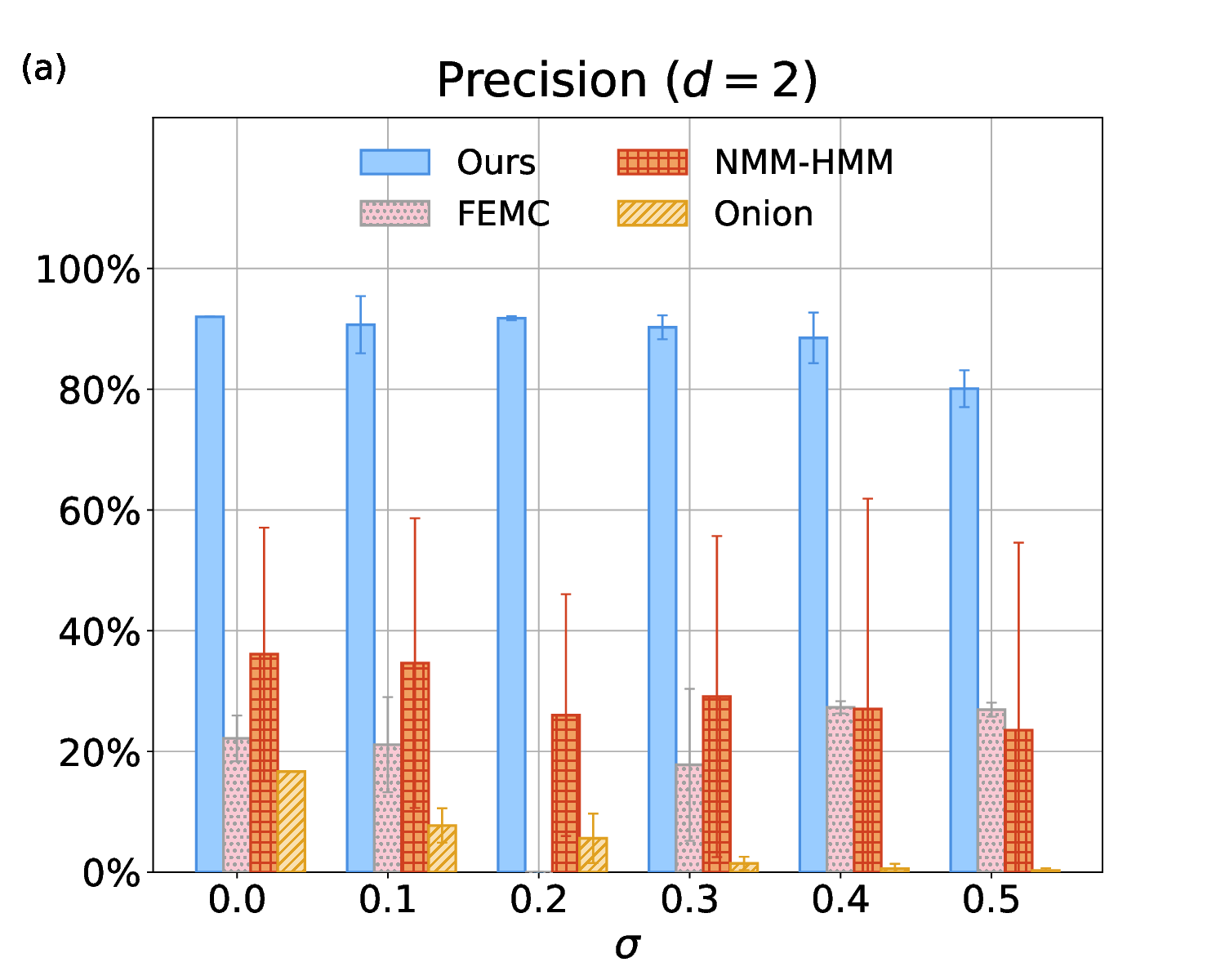}
		\includegraphics[width=0.425\textwidth]{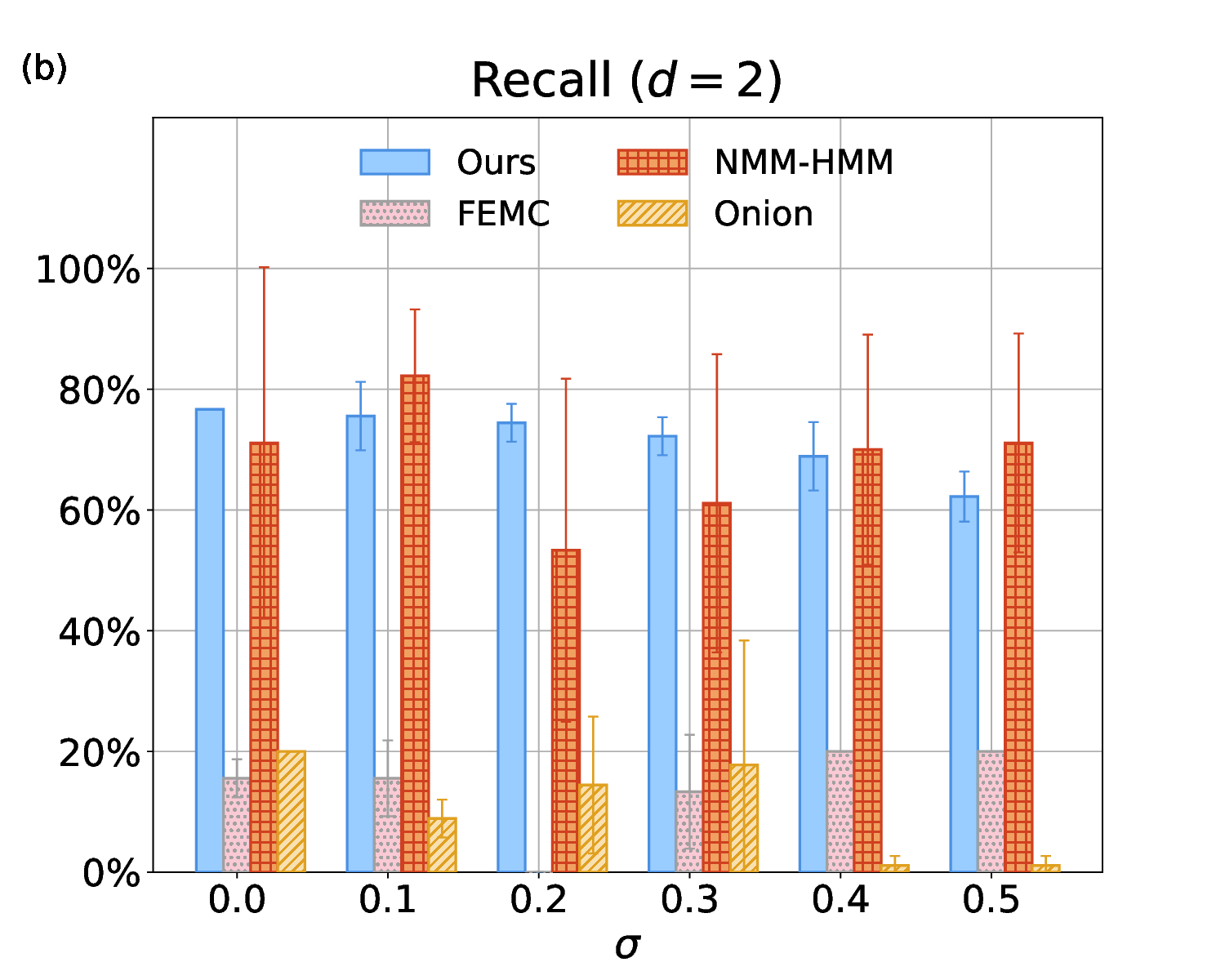} 
        
        \vspace{0.45cm}
        
		\parbox[c]{15.0cm}{\footnotesize{\bf Fig.~\thefigure.} Precision and recall of transition-event detection obtained by different methods for the Langevin dynamics example with $d=2$ under varying noise levels. The bars show the mean values over five independent runs, and the error bars indicate the corresponding standard deviations. (a) Precision; (b) recall.}
		\label{fig:onion2d_PR}
	\end{figure}

\begin{figure}[!h]
		\centering
		\refstepcounter{figure}
		\includegraphics[width=0.425\textwidth]{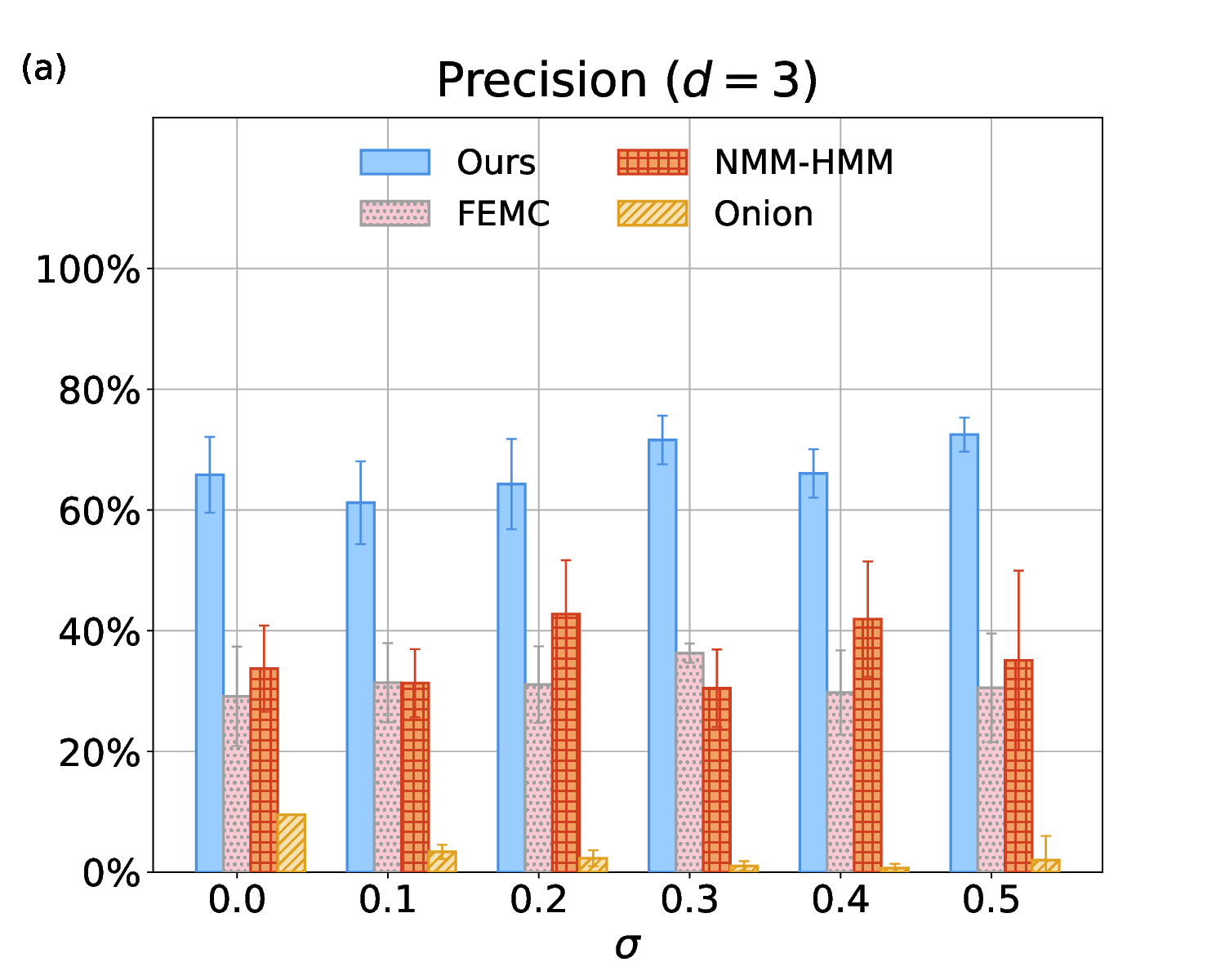}
		\includegraphics[width=0.425\textwidth]{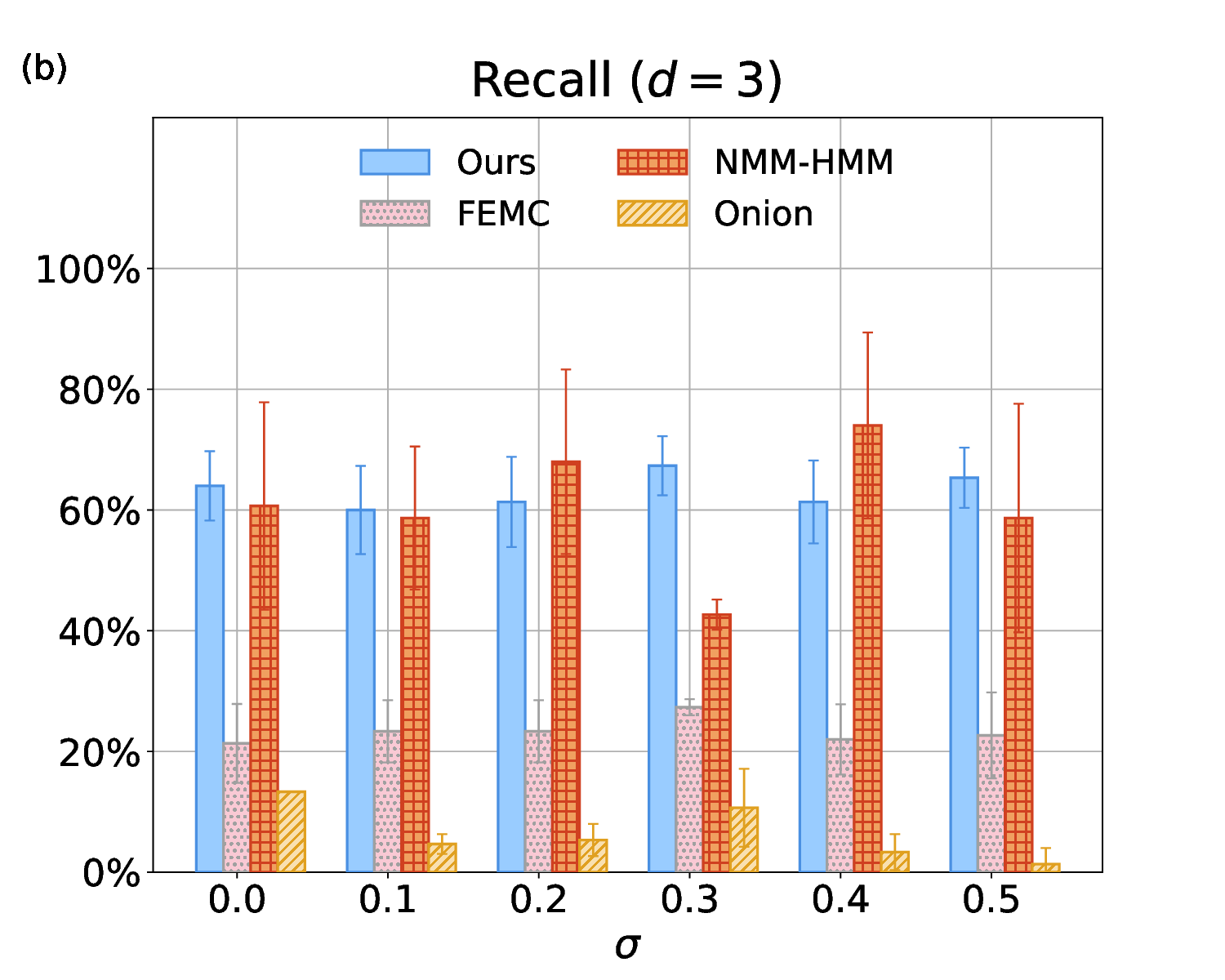} 
        
        \vspace{0.45cm}
        
		\parbox[c]{15.0cm}{\footnotesize{\bf Fig.~\thefigure.} Precision and recall of transition-event detection obtained by different methods for the Langevin dynamics example with $d=3$ under varying noise levels. The bars show the mean values over five independent runs, and the error bars indicate the corresponding standard deviations. (a) Precision; (b) recall.}
		\label{fig:onion3d_PR}
	\end{figure}

For completeness, \Cref{fig:onion2d_PR,fig:onion3d_PR} report
precision and recall for the Langevin dynamics examples.
The proposed method achieves the highest mean
precision at all tested noise levels in both systems. The ranking
by mean recall varies with the system and the noise level. NMM-HMM and FEMC also exhibit relatively stable performance, but with consistently lower precision than the proposed method. In addition, Onion clustering yields the lowest performance and is substantially more sensitive to observational noise, resulting in a marked deterioration in the identification of metastable-state transitions.

\section*{Appendix F: Ablation analysis of noise and sample size effects}
\refstepcounter{section}
\label{app:Ablation}
\addcontentsline{toc}{section}{Appendix F: Ablation analysis of noise and sample size effects}

\begin{figure}[t]
    \centering
    \refstepcounter{figure}
    \includegraphics[width=15.0cm]{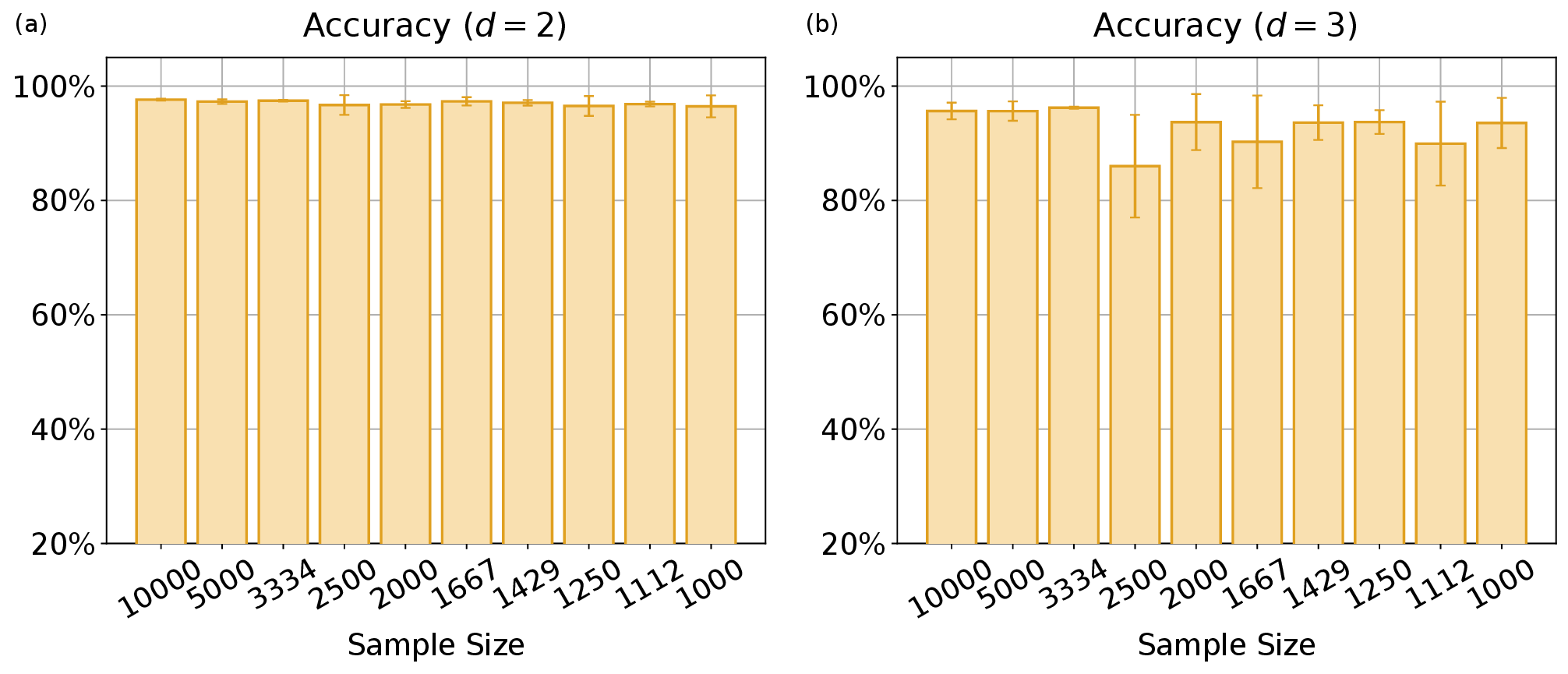}
    
    \vspace{0.45cm}
    
    \parbox[c]{15.0cm}
    {\footnotesize\textbf{Fig.~\thefigure.}
    Segmentation accuracy for the Langevin dynamics
    examples at different training sample sizes. The horizontal axis
    gives the number of frames retained by uniform subsampling.
    Accuracy is evaluated on the complete original trajectory for
    each training sample size. Bars show the mean accuracy over
    five independent runs, and error bars show the corresponding
    standard deviations. (a) \(d=2\). (b) \(d=3\).}
    \label{fig:sample_ablation}
\end{figure}

The influence of training sample size on segmentation accuracy in the
Langevin dynamics examples is examined in \cref{fig:sample_ablation}.
We vary the training sample size by retaining every
\(n_{\mathrm{sub}}\)-th frame of the original trajectory. For each
subsampled training set, timestamps are also normalized by using
\(t:=(t-t_{\min})/(t_{\max}-t_{\min})\), where \(t_{\min}\)
and \(t_{\max}\) are the original timestamps of the first and last
retained frames, respectively. The feature values of the retained
frames are kept as recorded, and we evaluate each fitted model on the
complete original trajectory. During evaluation, we apply the same
normalization to the timestamp of each original frame, using the
\(t_{\min}\) and \(t_{\max}\) of the corresponding training set, and
clip values outside \([0,1]\) to the nearest endpoint. We then
compute accuracy by comparing the predicted label of each frame
with its reference label.

As shown in \cref{fig:sample_ablation}(a), segmentation accuracy
remains high in the two-dimensional example as the training sample
size decreases. The metastable states are well separated in the
observation space, which helps the model distinguish them even
with fewer training samples. In the three-dimensional example, reducing the number of frames
used for training affects segmentation performance, but the
segmentation accuracy on the full original trajectory, averaged
over five independent runs, still exceeds \(80\%\) for every training
sample size shown in \cref{fig:sample_ablation}(b).

The sensitivity to training sample size observed in the
three-dimensional example may partly reflect the difficulty of
estimating regime-specific velocity fields from fewer observations.
Each field is learned from samples that characterize the observation
distribution within its regime. As the training set shrinks, the
field estimates may become less accurate, particularly for regimes
with low occupancy, making those regimes harder to distinguish.

\begin{figure}[t]
    \centering
    \refstepcounter{figure}
    \includegraphics[width=15.0cm]{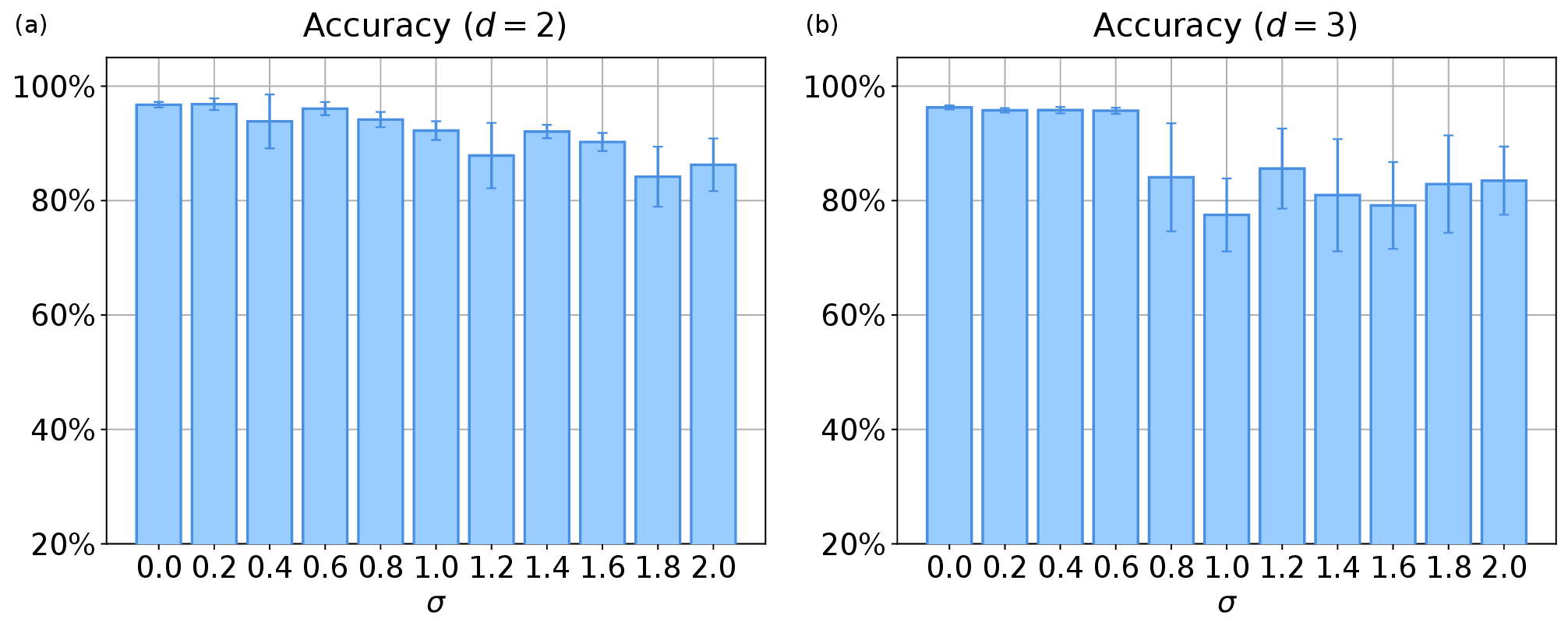}
    
    \vspace{0.45cm}
    
    \parbox[c]{15.0cm}
    {\footnotesize\textbf{Fig.~\thefigure.}
    Segmentation accuracy for the Langevin dynamics examples at
    different observational noise levels. Bars show the mean accuracy
    over five independent runs, and error bars show the corresponding
    standard deviations. (a) \(d=2\). (b) \(d=3\).}
    \label{fig:onise_ablation}
\end{figure}

We further investigate robustness to observational noise over a
broader range of noise levels than in Sec.~6.1, as shown in
\cref{fig:onise_ablation}. The flow-matching model can accommodate
moderate noise in the observation distributions, while temporal
regularization discourages spurious switching between regimes.
Stronger noise can obscure distributional differences between
regimes, making the velocity fields more difficult to estimate and the
resulting state assignments less reliable.

	\addcontentsline{toc}{chapter}{Acknowledgment}
	\section*{Acknowledgment}
	X. Wang's work is supported by the NSF of China (No. 12601827). L. Guo's work is supported by the NSF of China (Nos. 92270115, 12071301), and Henan Academy of Sciences (No. 232019024). H. Wu's work is supported by the NSF of China (No. 12571463).

	\addcontentsline{toc}{chapter}{References}
	\let\oldthebibliography\thebibliography
	\let\oldendthebibliography\endthebibliography
	\renewenvironment{thebibliography}[1]{%
		\oldthebibliography{#1}%
		\footnotesize
		\itemsep=-3pt plus.2pt minus.2pt
	}{\oldendthebibliography}
	\bibliographystyle{iopart-num}
	\bibliography{reference}
	
\end{document}